\documentclass[journal]{IEEEtran}

\usepackage{amsmath,amssymb,amsfonts}
\usepackage{booktabs}
\usepackage{multirow}
\usepackage{array}
\usepackage{graphicx}
\usepackage{url}
\usepackage[hidelinks]{hyperref}
\hypersetup{pdftitle={MIRACLE: A Benchmark for Robot Imitation from Actionless Demonstrations under Embodiment Shift}, pdfauthor={Ali Younes, Vignesh Prasad, Davide Tateo, Georgia Chalvatzaki}}
\usepackage{cite}
\usepackage{pifont}
\usepackage{xcolor}
\usepackage{colortbl}
\definecolor{bestcell}{rgb}{0.83,0.94,0.83}
\definecolor{secondcell}{rgb}{0.90,0.96,0.90}
\definecolor{thirdcell}{rgb}{0.95,0.98,0.95}
\definecolor{groupblue}{HTML}{D6E4F2}
\definecolor{groupsand}{HTML}{F1E3C8}
\definecolor{groupgreen}{HTML}{DCEFDC}
\newcommand{\best}[1]{\cellcolor{bestcell}\textbf{#1}}
\newcommand{\second}[1]{\cellcolor{secondcell}#1}
\newcommand{\third}[1]{\cellcolor{thirdcell}#1}
\usepackage{tabularx}
\usepackage{enumitem}
\usepackage{stfloats}
\usepackage{subcaption}
\usepackage{float}
\usepackage{xspace}

\newcommand{\cmark}{\checkmark}

\newcommand{\ifo}{IfO\xspace}

\title{MIRACLE: A Benchmark for Robot Imitation from Actionless Demonstrations under Embodiment Shift}

\author{Ali~Younes, Vignesh~Prasad, Davide~Tateo, and Georgia~Chalvatzaki%
\thanks{A.~Younes, V.~Prasad, and G.~Chalvatzaki are with the PEARL Lab, Dept.\ of Computer Science, TU Darmstadt, Germany. G.~Chalvatzaki is also with Hessian.AI, Darmstadt, Germany. D.~Tateo is with the Dept.\ of Computer Science, Lund University, Sweden. Corresponding author: A.~Younes (e-mail: ali.younes@tu-darmstadt.de). This work has been submitted to the IEEE for possible publication. Copyright may be transferred without notice, after which this version may no longer be accessible.}\vspace{-18pt}}

\begin{document}
\maketitle

\begin{abstract}
Imitation from observation allows a robot to learn from demonstrations without expert actions or task rewards, even when recorded with a different body. Existing evaluations offer limited insight into such embodiment shift: learning in the same embodiment does not test it, while severe transfer can leave the tested methods near the performance floor. We introduce MIRACLE, an imitation-from-observation benchmark that shares actionless demonstrations across target embodiments with different control interfaces, and spans tasks with different interaction requirements and graded initial-state shifts. Across task-embodiment pairs, how well an evaluated method performs depends on the task and body, and a result on one pair offers limited guidance for another. Nominal scores also become less informative as initial states deviate from the demonstrations. MIRACLE-Real deploys policies trained in a calibrated point-mass simulation zero-shot on a Franka arm. Across 600 physical trials, simulated performance transfers to contact-free reaching but becomes less reliable for object interaction, with checkpoints scoring 1.00 in simulation achieving physical scores from 0.00 to 0.70. Replaying measured resets and actions in simulation points to mismatched object orientation and contact as potential causes. MIRACLE thus provides a testbed for developing imitation-from-observation methods whose performance persists across tasks, bodies, initial states, and hardware.
\end{abstract}


\begin{figure*}[!t]
    \centering
    \vspace{-22pt}
    \includegraphics[width=\textwidth]{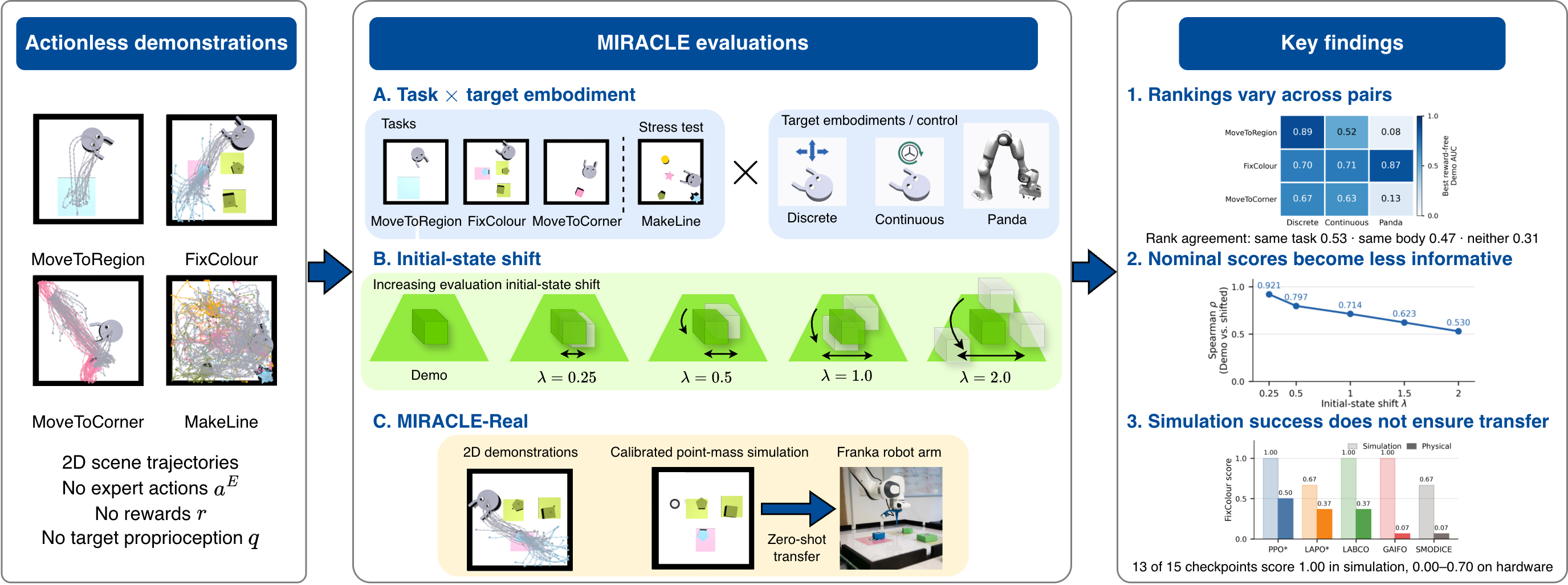}
    \caption{\textbf{Overview of MIRACLE.}
Task-specific, 2D actionless demonstrations are shared across target embodiments. \textbf{A:} Three core tasks (\textsc{MoveToRegion}, \textsc{FixColour}, and \textsc{MoveToCorner}) are evaluated with discrete and continuous mobile robots and a Panda arm; \textsc{MakeLine} is a separate long-horizon stress condition. \textbf{B:} The same trained policies are evaluated under graded initial-state shift. \textbf{C:} In MIRACLE-Real, policies trained in a calibrated point-mass simulation are deployed zero-shot on a Franka robot arm. Plots at right show the best reward-free nominal learning AUC (area under the learning curve) per task-embodiment pair, decreasing agreement between nominal and perturbed scores as initial-state shift increases, and the gap between simulated and physical \textsc{FixColour} scores for nominally trained checkpoints. PPO\textsuperscript{*} and LAPO\textsuperscript{*} observe task reward.
}
    \vspace{-10pt}
    \label{fig:teaser}
\end{figure*}

\section{Introduction}
\label{sec:introduction}
Imitation learning allows robots to acquire behaviours from demonstrations, but conventional approaches typically rely on action-labelled trajectories collected on the target robot. Large robot datasets have expanded the scale and diversity of this supervision~\cite{Brohan2022RT1,Brohan2023OpenX}; however, their action labels remain tied to the robots and control interfaces used to record them. Imitation from observation (IfO) offers an alternative route, in which the learner uses demonstrated scene evolution without observing the controls that produced it~\cite{Torabi2019Survey,Torabi2018BCO,Torabi2019GAIFO,Ma2022SMODICE}. We study a setting in which demonstrations contain no expert actions, task rewards, or target-robot proprioception and may come from a body with different morphology, control interface, and dynamics. Consequently, the learner must infer the task-relevant behaviour from the observed evolution of the scene and realise it through its own controls.

Evaluating this setting requires tests that capture embodiment shift while still distinguishing between methods. For instance, removing expert actions from D4RL PointMaze~\cite{Fu2020D4RL} produces an observation-only imitation problem, but the learner retains the demonstrator's point-mass body and dynamics. In contrast, replacing that learner with an Ant from the same demonstrations introduces a large shift in morphology and control, and in our evaluation, every tested method remains near the performance floor. The first setting distinguishes methods without testing embodiment transfer, whereas the second tests transfer but provides little comparative information. Neither shows \emph{how} imitation performance changes across tasks, target embodiments, and evaluation conditions.

MIRACLE addresses this gap by varying these factors in a controlled way (Fig.~\ref{fig:teaser}). For each task, the benchmark shares 2D actionless demonstrations and a scoring rule across target embodiments with different control interfaces, allowing performance to be compared without changing the supervision or success criterion. Three core tasks define the task axis (Fig.~\ref{fig:teaser}A): \textsc{MoveToRegion} is contact-free reaching, \textsc{FixColour} requires identifying and removing an incorrectly placed object, and \textsc{MoveToCorner} involves directed transport of an object. A separate \textsc{MakeLine} task provides a long-horizon, multi-object stress condition. A discrete mobile robot, a continuous differential-drive robot, and a Panda arm are evaluated on all four tasks, giving nine core task-embodiment pairs and 12 pairs in total. The framework measures robustness by evaluating the same policies under progressively larger shifts in the initial-state distribution without further training (Fig.~\ref{fig:teaser}B), and provides a common interface for training either a separate policy per pair or a single policy shared across tasks, embodiments, or both.

Across the nine core pairs, how well an evaluated method performs depends on the task and body. A method that performs well on one pair can fail on another that shares its task or body, and no method is best on every pair. This variation suggests that, under embodiment shift, inferring the demonstrated task is only part of the problem, since the target body must also realise it. On contact-free reaching with the Panda arm, the reward-available references (marked with an asterisk throughout) learn the task while every reward-free method remains near the floor. The arm's control interface contributes to this difficulty, as simplifying it from joint-position targets to planar end-effector control improves learning on tasks requiring object transport (Section~\ref{sec:performance}). Methods that reconstruct actions face an additional requirement, as they learn to label actions from their own interactions, which rarely move objects in undirected exploration. Consistent with this, action labelling, the strongest reward-free approach when the learner keeps the demonstrator's body, performs worst on MIRACLE. Consequently, a result on one pair offers limited guidance for another, as method rankings agree only partially across pairs. A result also transfers poorly when the evaluation conditions or the training regime change. As the initial-state perturbation grows, nominal scores become less informative. Without a task signal, reward-free methods can also lose performance they had already acquired before reaching the final checkpoint. When one policy is shared across tasks, bodies, or both, scores are lower under the configured budgets, so results from separately trained policies do not carry directly to shared policies either.

MIRACLE-Real extends the evaluation to the physical world, using a Franka Panda robot arm in an arena with 3D-printed objects. It is equipped with a calibrated point-mass simulation for training policies and an autonomous object-reset system for repeated physical evaluation (Fig.~\ref{fig:teaser}C). Because the simulation and the real robot share task-level observation and action interfaces, simulation-trained policies are deployed zero-shot without modification. Across $600$ physical trials, simulated performance transfers to contact-free reaching (all $300$ \textsc{MoveToRegion} trials reach the target) but becomes less reliable for object interaction (\textsc{FixColour} checkpoints with a perfect simulation score reach physical scores of only $0.00$--$0.70$). Replaying the measured resets and the executed actions in simulation shows that the uncontrolled object orientation and the response of objects to contact can each change the outcome. Recorded physical trajectories also show that identical reaching scores can hide different behaviours.

Together, MIRACLE's findings suggest that an \ifo method intended for use across embodiments should be judged by whether its performance persists across tasks, bodies, initial states, and hardware. Such persistence likely depends on grounding the demonstrated task in the target's own interaction and controls. MIRACLE measures this persistence by evaluating performance across tasks and bodies, testing policies under initial-state shift, and connecting simulated results to physical task outcomes and behaviour through MIRACLE-Real.

\paragraph*{Contributions}
We provide \textbf{(i) MIRACLE}, a benchmark that shares task-specific actionless demonstrations across target embodiments with different control interfaces, spans tasks with different interaction requirements and graded initial-state shifts, and supports separate or shared-policy training; \textbf{(ii) reference results} for adapted representative IfO methods across nine core task-embodiment pairs and shared-policy regimes, with single-factor controls; and \textbf{(iii) MIRACLE-Real}, a Franka robot arm protocol with a calibrated point-mass simulation and autonomous reset for repeated zero-shot physical evaluation, with replays of the measured resets and actions in simulation.

\section{Related Work}
\label{sec:related}

Relevant work concerns learning from actionless demonstrations and evaluating imitation as tasks, embodiments, and initial states change.

\paragraph{Imitation from observation and cross-embodiment learning}
Existing IfO methods differ in how they construct supervision from actionless demonstrations. Action-reconstruction methods infer missing controls or latent actions~\cite{Torabi2018BCO,Schmidt2024LAPO}; adversarial IfO methods derive reward signals from expert and learner distribution matching~\cite{Torabi2019GAIFO,Huang2024DIFO}; and occupancy-based approaches match state visitation or observation transitions~\cite{Ma2022SMODICE,Mao2024ODICE,Sikchi2024DILO}. Under embodiment shift, these approaches must additionally cope with changes in target control and dynamics~\cite{Gangwani2020I2L,Liu2020SAIL}. Cross-embodiment methods address this mismatch through different mechanisms: invariant feature spaces transfer skills between morphologies~\cite{Gupta2017Invariant}, XIRL learns transferable representations and visual rewards~\cite{Zakka2022XIRL}, OKAMI retargets object-aware motion from a single human video~\cite{Li2025OKAMI}, and X-Sim uses object motion from human video to train robot-specific policies through real-to-sim-to-real learning~\cite{Dan2025XSim}. MIRACLE complements these methods with a common framework for testing whether their performance persists under controlled shifts in evaluation.

\paragraph{Benchmarks for robustness and embodiment shift}
Prior benchmarks examine robustness and embodiment shift from different perspectives (Table~\ref{tab:benchmark_positioning}). D4RL~\cite{Fu2020D4RL} provides standard offline control datasets; removing expert actions in our evaluation yields an observation-only setting in which the learner and demonstrator still share the same embodiment and dynamics. MAGICAL~\cite{Toyer2020MAGICAL} studies controlled environment variation, while X-MAGICAL~\cite{Zakka2022XIRL} extends this setting to four embodiments that differ in end-effector, shape, and dynamics on a sweeping task, and learns rewards from demonstration videos. LocoMuJoCo~\cite{AlHafez2023LocoMuJoCo} considers different locomotion morphologies, whereas Open-X Embodiment~\cite{Brohan2023OpenX} and RoboMIND~\cite{Wu2024RoboMIND} emphasise large-scale multi-task, multi-robot data. The Imitator Game~\cite{Zhou2026ImitatorGame} progressively increases the gap between human demonstrations and robot execution scenes, including physical evaluation. X-MAGICAL is the closest setting, but its embodiments are 2D agents on a sweeping task, and it is used to learn rewards from video, not to compare IfO methods under a shared protocol. MIRACLE instead holds the actionless demonstrations and scoring rule fixed while varying the task's interaction requirements, the target's type of control (discrete commands, differential drive, and joint-position control of an arm), and the initial-state distribution, so that each method can be tested on whether its performance persists from one setting to another, a question that a single task or a single type of control cannot answer. MIRACLE-Real extends this test to zero-shot physical deployment from a calibrated point-mass simulation to a Franka robot arm.

\begin{table*}[t]
\centering
\small
\caption{\textbf{Comparison with representative imitation and cross-embodiment benchmarks.}
$\checkmark$ indicates that the corresponding property is an explicit benchmark or evaluation dimension;
$\circ$ indicates partial or secondary coverage; and -- indicates that it is not a primary focus.}
\vspace{-5pt}
\label{tab:benchmark_positioning}

\renewcommand{\arraystretch}{1.13}
\setlength{\tabcolsep}{5.0pt}

\begin{tabular}{@{}lccccccc@{}}
\toprule
\textbf{Benchmark}
&
\shortstack{\textbf{Actionless}\\\textbf{demos}}
&
\shortstack{\textbf{Cross-}\\\textbf{embodiment}}
&
\shortstack{\textbf{Object}\\\textbf{interaction}}
&
\shortstack{\textbf{Controlled}\\\textbf{variation}}
&
\shortstack{\textbf{ initial-}\\\textbf{state shift}}
&
\shortstack{\textbf{Multi-task /}\\\textbf{multi-robot}}
&
\shortstack{\textbf{Physical}\\\textbf{evaluation}}
\\
\midrule

D4RL~\cite{Fu2020D4RL}
& -- & -- & $\circ$ & -- & -- & \cmark & -- \\

MAGICAL~\cite{Toyer2020MAGICAL}
& -- & -- & \cmark & \cmark & \cmark & $\circ$ & -- \\

X-MAGICAL~\cite{Zakka2022XIRL}
& \cmark & \cmark & \cmark & \cmark & $\circ$ & $\circ$ & -- \\

LocoMuJoCo~\cite{AlHafez2023LocoMuJoCo}
& \cmark & \cmark & -- & $\circ$ & -- & $\circ$ & -- \\

Open-X Embodiment~\cite{Brohan2023OpenX}
& -- & \cmark & \cmark & -- & -- & \cmark & \cmark \\

RoboMIND~\cite{Wu2024RoboMIND}
& -- & \cmark & \cmark & -- & -- & \cmark & \cmark \\

Imitator Game~\cite{Zhou2026ImitatorGame}
& \cmark & \cmark & \cmark & \cmark & $\circ$ & \cmark & \cmark \\

\midrule

\textbf{MIRACLE}
& \cmark & \cmark & \cmark & \cmark & \cmark & \cmark & \cmark \\

\bottomrule
\end{tabular}
\end{table*}

\section{Actionless Imitation under Embodiment Shift}
\label{sec:problem}

\subsection{Problem Setting}

An expert dataset contains observation-only trajectories
\begin{equation}
D^E=\{\tau_i^E\}_{i=1}^{N_E},
\qquad
\tau_i^E=(x^E_{i,0},\ldots,x^E_{i,T_i}),
\label{eq:expert_dataset}
\end{equation}
where $x^E$ is a shared object-centric scene description. It contains the entities and attributes from which the task-relevant behaviour must be inferred, including information incidental to the task. The demonstrations contain no expert actions, rewards, success labels, or target-robot proprioception. A task token $t_e$ identifies the task but does not specify the active relation or solution in a particular episode.
The object-centric interface abstracts away raw visual correspondence, allowing the evaluation to focus on task inference and embodiment shift; such entity-based representations support relational and compositional generalisation~\cite{Zambaldi2019Relational,Locatello2020Slot,Kapl2026ObjectCentric}. MIRACLE-Real reconstructs this representation from camera observations.

A target embodiment $r$ observes the corresponding scene $x_t^r$ together with the target proprioceptive input
\begin{equation}
p_t^r=(q_t^r,\dot q_t^r),
\end{equation}
acts through an embodiment-specific action space $\mathcal A_r$, and evolves according to transition dynamics $P_r$. Expert and learner therefore share a semantic scene description but need not share an action space, controllable state, morphology, dynamics, or visitation distribution. Although both operate in the same task-level scene space $\mathcal X$, their different control interfaces and dynamics may cause them to visit different regions of that space~\cite{Gangwani2020I2L,Liu2020SAIL}.

The learner may collect its own transitions
\begin{equation}
(x_t^r,p_t^r,a_t^r,x_{t+1}^r,p_{t+1}^r),
\end{equation}
which show how its controls affect the scene.
The objective is to learn a target policy that accomplishes the demonstrated task through the target body,
\begin{equation}
\pi_r(a_t\mid x_t^r,p_t^r,t_e,r_e),
\label{eq:target_policy}
\end{equation}
where $r_e$ identifies the target embodiment. The main experiments train a separate policy for each task-embodiment pair; the shared-policy experiments train one policy across several pairs, conditioned on $t_e$ and $r_e$ (Section~\ref{sec:shared_regimes}).

Different visitation distributions do not necessarily prevent imitation, because the learner does not need to reproduce the expert's trajectory exactly. It needs to produce the same task-relevant effect on the scene through its own control interface, such as moving the same object into the same region, and its own interaction shows which demonstrated effects its body can produce. Such interaction, however, does not guarantee that the intended task can be inferred from the demonstrations. The reward-available references provide evidence of task learnability with reward under the evaluated control interfaces and interaction budgets, and a scripted controller solves \textsc{MoveToCorner} with the Panda through either of its control interfaces (Section~\ref{sec:results_miracle}). Reward-free methods receive no task reward or success criterion during training.

\subsection{How IfO Methods Approach the Problem}

Without expert controls, IfO methods differ mainly in the intermediate supervision they construct from the observed scene evolution. We group the methods considered in this work into five families and state how each is adapted to the actionless, cross-embodiment setting.

\begin{itemize}[leftmargin=*]

    \item \textbf{Action labelling.}
    BCO~\cite{Torabi2018BCO} learns an inverse-dynamics model from learner interaction and uses it to label expert transitions before behavioural cloning. LABCO extends this principle by inferring latent actions and decoding them into the target embodiment, thereby removing the requirement that the expert and learner share an action space.

    \item \textbf{Latent-action policies.}
    LAPO~\cite{Schmidt2024LAPO} learns a discrete latent-action representation through self-supervised forward and inverse modelling and trains a policy in that representation. In our experiments, LAPO\textsuperscript{*} uses task reward to learn target control and therefore serves as a reward-available reference.

    \item \textbf{Adversarial state matching.}
    GAIFO~\cite{Torabi2019GAIFO} avoids explicit reconstruction of expert actions by learning an imitation reward from a discriminator over expert and learner state transitions. Our implementation discriminates single task-conditioned scene states, an established GAIFO variant~\cite{Yang2019IDDM}. We adopt this variant because the demonstrator and the target embodiments move at different frequencies, so a discriminator over transitions could separate expert from learner based on these embodiment-specific dynamics rather than on task progress. DIFO~\cite{Huang2024DIFO} replaces the adversarial discriminator with a diffusion model of state transitions, and we give it the same single-state, task-conditioned input.

    \item \textbf{Inverse soft-$Q$ imitation.}
    IQ-Learn~\cite{Garg2021IQlearn} recovers an implicit imitation reward through a soft Bellman objective, and LS-IQ~\cite{AlHafez2023LSIQ} regularises this formulation with a bounded least-squares objective. Both were formulated for expert state-action pairs; in our actionless protocol, an inverse-dynamics model trained on learner interaction assigns target actions to the expert transitions.

    \item \textbf{Occupancy and value matching.}
    SMODICE~\cite{Ma2022SMODICE} aligns expert and learner state occupancies through density-ratio estimation and weighted behavioural cloning. OSMODICE extends this formulation with orthogonal value-gradient updates~\cite{Mao2024ODICE}, and DILO~\cite{Sikchi2024DILO} uses a dual objective defined directly over observation transitions. All three were proposed for fixed offline datasets. We use online adaptations in which transitions collected by the learner throughout training update the discriminator or value function and the weighted behavioural-cloning policy, so the learner data change during training.

\end{itemize}

LABCO is introduced in this work, whereas the other methods follow their published objectives with the adaptations listed above, so we give its formulation in full. From its own transitions $(x_t^r,p_t^r,a_t^r,x_{t+1}^r)\in D^r$, the learner trains an inverse model $\phi$, which maps a scene transition to a latent action, jointly with a decoder $p_\psi$ that maps the latent action to the target controls,
\begin{equation}
\mathcal L_{\mathrm{IDM}}
=
-\mathbb E_{D^r}
\big[
\log p_\psi
\big(a_t^r\mid \phi(x_t^r,x_{t+1}^r),r_e,p_t^r\big)
\big].
\end{equation}
The expert transitions are then labelled as $z_t^E=\phi(x_t^E,x_{t+1}^E)$, and a latent policy is fitted by behavioural cloning,
\begin{equation}
\mathcal L_{\mathrm{BC}}
=
-\mathbb E_{D^E}
\big[
\log \pi_z(z_t^E\mid x_t^E,t_e)
\big],
\end{equation}
so that the target acts through $z_t\sim\pi_z(\cdot\mid x_t^r,t_e)$ and $a_t^r\sim p_\psi(\cdot\mid z_t,r_e,p_t^r)$. As in BCO$(\alpha)$~\cite{Torabi2018BCO}, the models are first trained on random transitions and then refined on interactions collected by the current policy. LABCO thus differs from BCO by labelling expert transitions with latent actions rather than target actions. It also differs from LAPO, which learns latent actions from the demonstrations, whereas LABCO learns them from learner transitions with target-action supervision, so no task reward is needed to ground them in the target controls.

The families differ in what they must infer from the learner's own interaction. Action- and soft-Q-based approaches (LABCO, IQ-Learn, and LS-IQ) must assign actions (explicit or latent) to demonstrated transitions. Their ability to infer these actions depends, in part, on how well the learner's own experience reflects the relevant state changes. Adversarial and occupancy approaches (GAIFO, DIFO, SMODICE, OSMODICE, and DILO) can instead construct an imitation signal from states or state transitions, thereby avoiding the explicit reconstruction of expert controls. Even when a method identifies a useful task-level transition, a new embodiment may require substantially different actions, intermediate states, or trajectories to realise it.

The next section evaluates methods from all five families, together with PPO~\cite{Schulman2017PPO}, which uses task reward without the demonstrations, on PointMaze with the learner using the demonstrator's body and on PointMaze-to-AntMaze transfer. For computational reasons, the full MIRACLE evaluation then carries LABCO, GAIFO, and SMODICE as representatives of action labelling, adversarial state matching, and occupancy matching, together with PPO\textsuperscript{*} and LAPO\textsuperscript{*} as reward-available references. Each adapted implementation was tested on an observation-only version of Gym Pendulum, which the released code reproduces. The reported results concern these implementations under the reported budgets and may differ from the original algorithms in their original settings.

\section{What Existing Evaluations Measure}
\label{sec:diagnostics}

\begin{figure*}[!t]
\centering
\vspace{-12pt}
\includegraphics[width=0.98\textwidth]{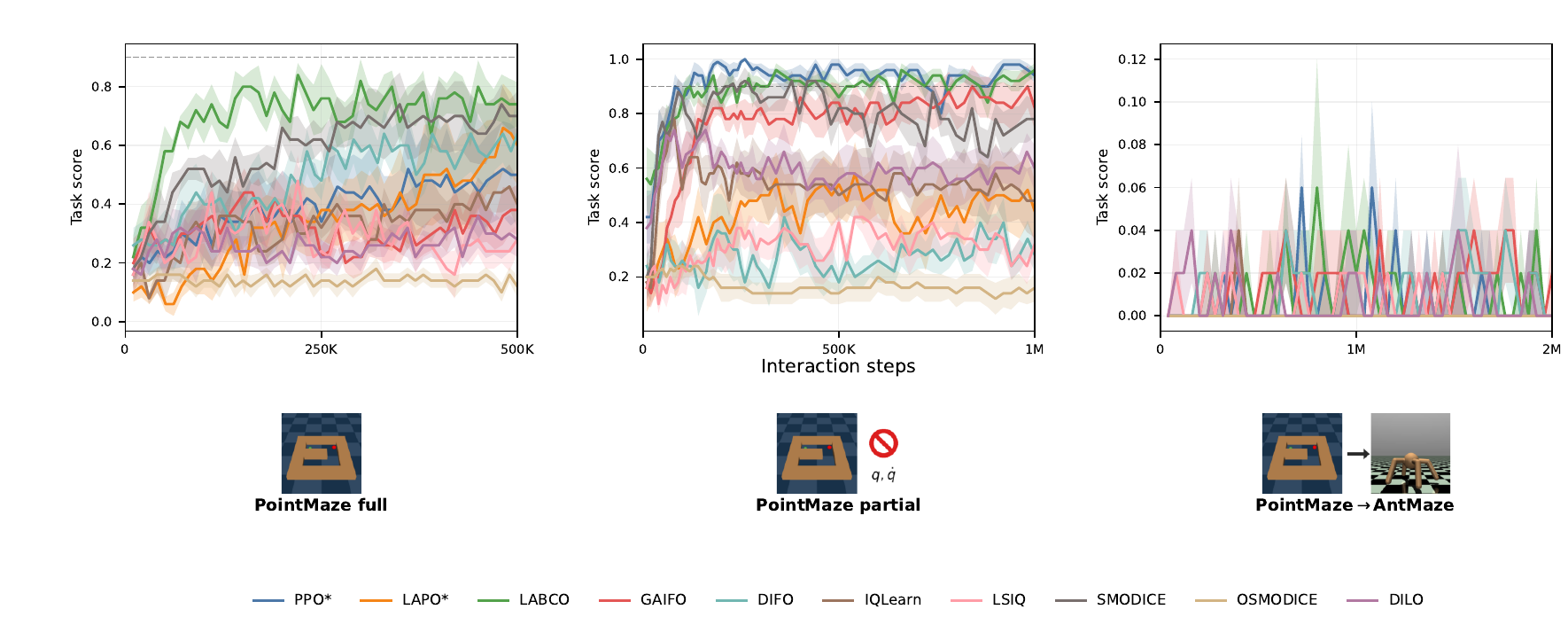}

\vspace{0.45em}

{\scriptsize
\renewcommand{\arraystretch}{1.12}
\setlength{\tabcolsep}{5.5pt}
\resizebox{0.94\textwidth}{!}{%
\begin{tabular}{lcccccc}
\toprule
&
\multicolumn{2}{c}{\textsc{PointMaze-full}}
&
\multicolumn{2}{c}{\textsc{PointMaze-partial}}
&
\multicolumn{2}{c}{\textsc{PointMaze}$\rightarrow$\textsc{AntMaze}}
\\
\cmidrule(lr){2-3}
\cmidrule(lr){4-5}
\cmidrule(lr){6-7}

\textbf{Method}
&
\textbf{SR} $\uparrow$
&
\textbf{AUC} $\uparrow$
&
\textbf{SR} $\uparrow$
&
\textbf{AUC} $\uparrow$
&
\textbf{SR} $\uparrow$
&
\textbf{AUC} $\uparrow$
\\
\midrule

PPO\textsuperscript{*}
& $0.50\pm0.42$
& $0.369\pm0.312$
& $0.94\pm0.07$
& $0.781\pm0.371$
& $0.00\pm0.00$
& $0.008\pm0.008$
\\

LAPO\textsuperscript{*}
& $0.60\pm0.37$
& $0.325\pm0.249$
& $0.44\pm0.31$
& $0.403\pm0.299$
& $0.00\pm0.00$
& $0.000\pm0.000$
\\

\midrule

LABCO
& \best{$0.74\pm0.21$}
& \best{$0.628\pm0.267$}
& \best{$0.96\pm0.07$}
& \best{$0.749\pm0.359$}
& $0.00\pm0.00$
& $0.010\pm0.012$
\\

GAIFO
& $0.38\pm0.24$
& $0.297\pm0.092$
& \second{$0.82\pm0.22$}
& \second{$0.674\pm0.350$}
& $0.02\pm0.06$
& $0.012\pm0.009$
\\

SMODICE
& \second{$0.70\pm0.23$}
& \second{$0.513\pm0.219$}
& \third{$0.78\pm0.18$}
& \third{$0.642\pm0.288$}
& $0.00\pm0.00$
& $0.000\pm0.000$
\\

DIFO
& \third{$0.64\pm0.31$}
& \third{$0.435\pm0.219$}
& $0.28\pm0.16$
& $0.255\pm0.169$
& $0.00\pm0.00$
& $0.010\pm0.011$
\\

IQ-Learn
& $0.40\pm0.23$
& $0.278\pm0.089$
& $0.48\pm0.38$
& $0.423\pm0.230$
& $0.00\pm0.00$
& $0.001\pm0.002$
\\

LS-IQ
& $0.28\pm0.14$
& $0.252\pm0.125$
& $0.32\pm0.16$
& $0.252\pm0.170$
& $0.00\pm0.00$
& $0.005\pm0.004$
\\

DILO
& $0.28\pm0.16$
& $0.227\pm0.082$
& $0.60\pm0.23$
& $0.501\pm0.261$
& $0.00\pm0.00$
& $0.008\pm0.006$
\\

OSMODICE
& $0.12\pm0.10$
& $0.128\pm0.080$
& $0.16\pm0.14$
& $0.135\pm0.114$
& $0.00\pm0.00$
& $0.000\pm0.000$
\\

\bottomrule
\end{tabular}%
}
}

\vspace{0.35em}

\caption{\textbf{Existing evaluations expose complementary but incomplete parts of cross-embodiment IfO.}
\textbf{Top:} learning curves evaluated with deterministic policy actions; lines are the mean over five independent training seeds and shaded bands are $\pm$1 standard error. PointMaze retains the demonstrator's point-mass embodiment and separates methods, whereas PointMaze$\rightarrow$AntMaze introduces substantial embodiment shift but places the evaluated methods near the floor.
\textbf{Bottom:} final success rate (SR) and normalised learning AUC for the same conditions. Arrows indicate the preferred direction. Values are mean $\pm$ Student-$t$ 95\% intervals over five training seeds. Among the reward-free \ifo methods, the \best{best}, \second{second}, and \third{third} are shaded within each column; PPO\textsuperscript{*} and LAPO\textsuperscript{*} are reward-available references and are uncoloured. The PointMaze$\rightarrow$AntMaze columns are left unshaded because no reward-free method exceeds $0.10$ there.}
\label{fig:diagnostic_curves}
\vspace{-12pt}
\end{figure*}

To motivate MIRACLE, we compare two evaluation regimes built on D4RL PointMaze~\cite{Fu2020D4RL}. Removing the expert actions creates an actionless imitation problem in which the learner keeps the demonstrator's body, and replacing the point-mass learner with an Ant introduces an embodiment shift while keeping the task and demonstrations. The first regime tests whether a method can learn from actionless demonstrations at all, and the second whether this ability survives a change of body. All conditions are evaluated with five training seeds.

\subsection{Actionless Imitation on the Same Embodiment}

When the learner keeps the demonstrator's point-mass body and dynamics, the evaluation separates the methods: LABCO, GAIFO, and SMODICE all perform well, with LABCO having the highest reward-free mean learning AUC (Fig.~\ref{fig:diagnostic_curves}). PointMaze therefore shows that the evaluated methods can learn from actionless demonstrations in the same embodiment, but it cannot show whether that ability survives a change of body.

The two \textsc{PointMaze} variants use the same task, demonstrations, and learner, but differ in the state representation: position only in \textsc{Partial}, compared to position and velocity in \textsc{Full}. Their interaction budgets also differ, with $1$M steps in \textsc{Partial} and $500$K in \textsc{Full}. Several methods score higher without velocity, with AUCs of $0.674$ and $0.297$ for GAIFO and $0.642$ and $0.513$ for SMODICE, while others change little or score higher in \textsc{Full}. Additional observation components can allow imitation learners to rely on features that distinguish the expert without defining the task~\cite{deHaan2019Causal,Zolna2020TRAIL}, and velocity may play this role here, although this is not isolated.

\subsection{Severe Embodiment Transfer}

To test embodiment transfer while keeping the task, we retain the PointMaze demonstrations, rescale them to AntMaze coordinates, and replace the point-mass learner with an Ant. The Ant differs in action space, proprioception, morphology, and transition dynamics. Under the evaluated protocol and budget, every method remains at or near the floor: final success never exceeds $0.02$, and learning AUCs lie between $0.000$ and $0.012$ (Fig.~\ref{fig:diagnostic_curves}). Even PPO\textsuperscript{*}, which uses task reward, remains near the floor, so these results do not isolate the difficulty of imitation from that of controlling the Ant. This does not show that the transfer is unsolvable, but under this protocol the shift obscures the differences between methods visible when the learner keeps the demonstrator's body, leaving little basis for comparing them under transfer.

Learning in the same embodiment separates methods but does not test embodiment transfer, whereas PointMaze$\rightarrow$AntMaze tests transfer but leaves every method near the floor. MIRACLE instead varies the task, the target embodiment, and the initial-state shift, rather than reducing transfer to a single severe condition.

\section{The MIRACLE Benchmark}
\label{sec:miracle}

MIRACLE compares tasks with different interaction requirements across target embodiments, and evaluates the same trained policies under controlled initial-state shifts. Within a task, the demonstrations, scene semantics, and scorer are shared across embodiments, while the target control interfaces and dynamics differ. We report results for each task-embodiment pair alongside aggregate results, rather than reducing the comparison to a single transfer score. The main experiments train one policy per pair; Section~\ref{sec:shared_regimes} trains one policy across tasks, embodiments, or both.

\subsection{Actionless 2D Demonstrations}

MIRACLE uses demonstrations adapted from the 2D MAGICAL benchmark~\cite{Toyer2020MAGICAL}. The demonstration set consists of 24 observation-only trajectories per task. They describe scene evolution without exposing expert actions, rewards, target-robot proprioception, or embodiment-specific control variables, and the same demonstrations are shared across target robots. Holding the demonstrations fixed allows differences between target embodiments to be studied without changing the expert supervision.

\subsection{Task and Embodiment Axes}

The core tasks span three interaction requirements: \textsc{MoveToRegion} is contact-free goal reaching, \textsc{FixColour} requires identifying and removing an incorrectly placed object, and \textsc{MoveToCorner} involves directed object transport. \textsc{MoveToRegion} succeeds when the robot is fully inside the goal region, and \textsc{FixColour} when no goal region overlaps, even partially, a block of a different colour, so moving a correctly placed block into a region of another colour also prevents success; \textsc{MoveToCorner} is scored by the block's progress towards the target corner. \textsc{MakeLine} is a separate long-horizon, multi-object stress condition, and the broader benchmark contains eight task families with task- and embodiment-conditioned learning regimes.

The target embodiments are a discrete mobile robot, a continuous differential-drive robot, and a Franka Panda arm. They receive the same object-centric observation format and use the same task scorer, but differ in morphology, controllable state, action interface, and dynamics. The shift relative to the 2D demonstrator differs between bodies. The discrete robot is geometrically close to the demonstrator, but selects one of 18 combined movement, turning, and gripper commands and has its own dynamics, so its shift lies in control and dynamics rather than morphology. The continuous robot adds a nonholonomic differential-drive constraint, under which a desired planar displacement depends on the robot's orientation. The Panda also changes morphology: it acts through absolute joint-position targets, and the task must be realised through the planar motion of its end effector. MIRACLE therefore holds the task definition fixed while changing how that task must be realised. Crossing the three core tasks with the three main embodiments yields nine core task-embodiment pairs. 

\subsection{Initial-State Shift}

\textsc{Demo} uses the nominal initial configuration of the demonstrations. \textsc{TestJitter}, adapted from MAGICAL's initial-scene randomisation~\cite{Toyer2020MAGICAL}, scales the positional and rotational perturbation bounds with $\lambda\in\{0.25, 0.5, 1, 1.5, 2\}$, where the nominal scale is $\lambda=1$. The nominal perturbation clearly varies the scene without excessive change. The same \textsc{Demo}-trained policies are evaluated across this ladder, so robustness is measured without additional training.

\subsection{Metrics and Evaluation Protocol}

Performance is measured by a task-specific score $S\in[0,1]$, using binary success where appropriate and graded progress where meaningful partial completion exists. MIRACLE defines its own scoring rules, which differ from those of MAGICAL because a 3D scene and several target embodiments require criteria that remain informative for every body. Episodes are not terminated early, and each episode is credited with the highest score it reaches, so a task counts as completed once its goal condition has been met, even if it is later undone. The same rule applies to all methods and embodiments, in simulation and on hardware. Learning performance is summarised by the final score and the budget-normalised area under the learning curve. 
Each task-embodiment cell uses five independent training seeds and is evaluated at $m=50$ checkpoints, with deterministic policy actions and ten episodes per checkpoint. For one training seed, let $k_j$ be the number of learner interactions at checkpoint $j\in\{1,\ldots,m\}$ and $S_j$ the mean episode score at that checkpoint. For an interaction budget $K$, the learning AUC is
\begin{equation}
\mathrm{AUC}_{\mathrm{learn}}
=
\frac{1}{K}
\sum_{j=1}^{m-1}
\frac{S_j+S_{j+1}}{2}
\left(k_{j+1}-k_j\right).
\label{eq:learning_auc}
\end{equation}
Peak-final loss is the difference between the highest recorded and the final checkpoint score. $\mathrm{AUC}_{\lambda}$ integrates the final score over the shift ladder, with \textsc{Demo} at $\lambda=0$, using the trapezoidal rule and dividing by $\lambda_{\max}=2$, after averaging the core pairs within each seed.

Separate-policy interaction budgets are 1M steps for \textsc{MoveToRegion}, 2M for \textsc{FixColour} and \textsc{MoveToCorner}, and 4M for \textsc{MakeLine}. Shared-policy budgets are 4M per body for multi-task training, 2M--8M per task for multi-embodiment training, and 10M for joint training (Section~\ref{sec:shared_regimes}). These budgets are distributed among the pairs included in each regime. Reported intervals are Student-$t$ 95\% intervals across training seeds, with core pairs first averaged within each seed to obtain aggregate results.
All bodies share a 30-dimensional action space in $[-1,1]$, from which each body reads its own components, and proprioception is zero-padded to a common size. Fixed task and embodiment embeddings condition the entity encoder through cross-attention~\cite{Vaswani2017Transformer}. The GAIFO and SMODICE policies, as well as LABCO's action decoder, also receive proprioception. Task definitions, scoring rules, reset distributions, and hyperparameters are included in the code.

\section{Simulation Results}
\label{sec:results_miracle}

\begin{table*}[t]
\centering
\caption{\textbf{Aggregate performance over MIRACLE's nine core task-embodiment pairs.}
The table summarises nominal \textsc{Demo} learning AUC, final score, peak-final loss, and performance over the initial-state-shift ladder ($\mathrm{AUC}_{\lambda}$). \textsc{MakeLine} is excluded. Values are mean $\pm$ Student-$t$ 95\% intervals over five training seeds, after averaging the nine core pairs within each seed. Arrows indicate the preferred direction. PPO\textsuperscript{*} and LAPO\textsuperscript{*} are reward-available references.}
\label{tab:miracle-aggregates}

{\small
\renewcommand{\arraystretch}{1.06}
\setlength{\tabcolsep}{10pt}
\begin{tabular}{lcccc}
\toprule
\textbf{Method}
&
\textbf{Demo AUC} $\boldsymbol{\uparrow}$
&
\textbf{Final} $\boldsymbol{\uparrow}$
&
\textbf{Peak--final loss} $\boldsymbol{\downarrow}$
&
$\boldsymbol{\mathrm{AUC}_{\lambda}}$ $\boldsymbol{\uparrow}$
\\
\midrule

PPO\textsuperscript{*}
& \(0.699\!\pm\!0.051\)
& \(0.793\!\pm\!0.102\)
& \(0.165\!\pm\!0.110\)
& \(0.429\!\pm\!0.044\)
\\

LAPO\textsuperscript{*}
& \(0.299\!\pm\!0.083\)
& \(0.340\!\pm\!0.099\)
& \(0.052\!\pm\!0.074\)
& \(0.231\!\pm\!0.021\)
\\

\midrule

LABCO
& \third{\(0.169\!\pm\!0.048\)}
& \third{\(0.178\!\pm\!0.076\)}
& \third{\(0.475\!\pm\!0.103\)}
& \third{\(0.118\!\pm\!0.038\)}
\\

GAIFO
& \best{\(0.565\!\pm\!0.069\)}
& \best{\(0.701\!\pm\!0.133\)}
& \best{\(0.177\!\pm\!0.075\)}
& \best{\(0.303\!\pm\!0.061\)}
\\

SMODICE
& \second{\(0.329\!\pm\!0.101\)}
& \second{\(0.244\!\pm\!0.151\)}
& \second{\(0.456\!\pm\!0.095\)}
& \second{\(0.147\!\pm\!0.069\)}
\\

\bottomrule
\end{tabular}
}
\end{table*}

\begin{figure*}[!t]
\centering

\includegraphics[width=\textwidth]
{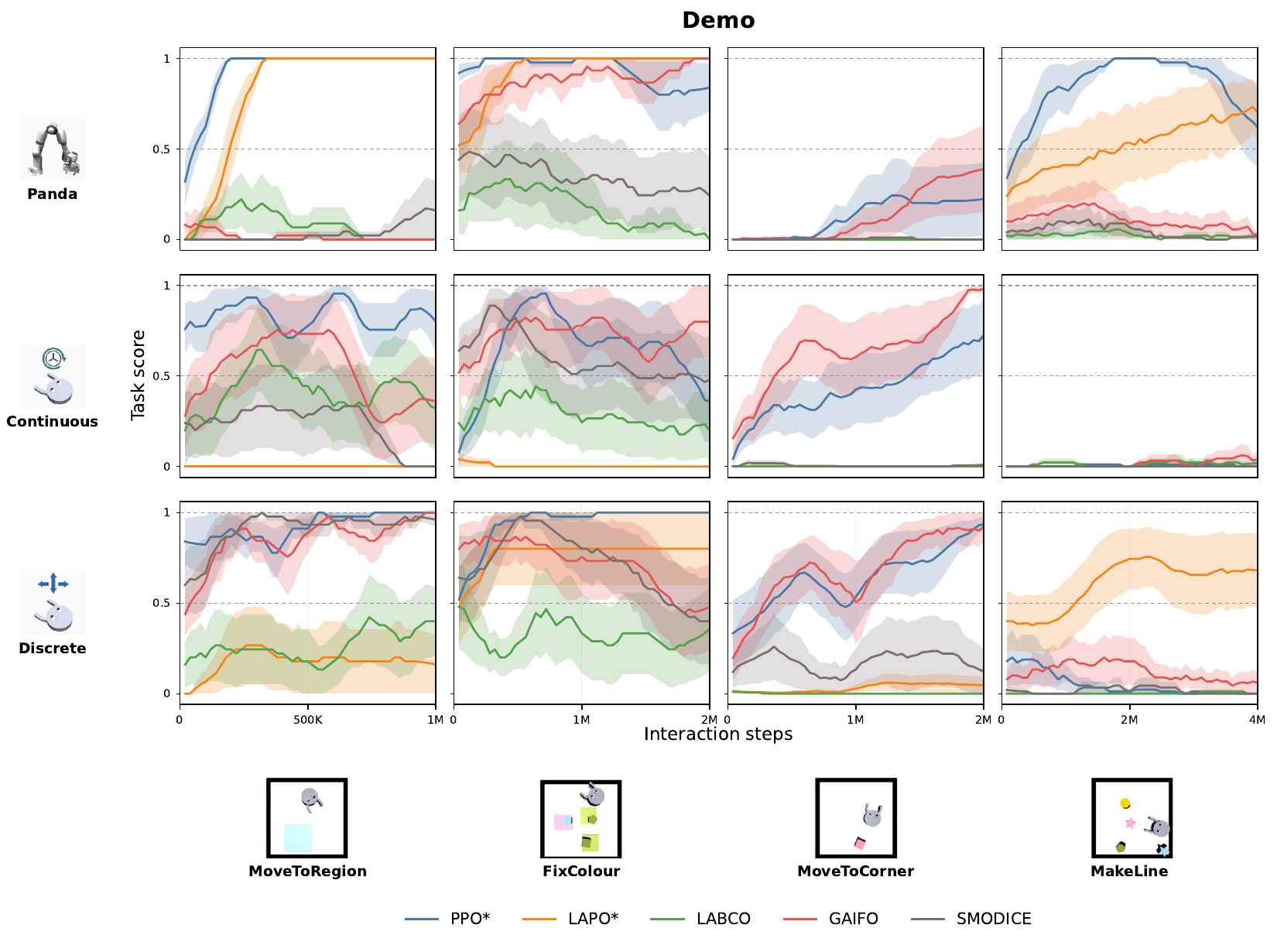}

\vspace{0.5em}

\begin{minipage}{\textwidth}
\centering
\small
\begin{tabular*}{\textwidth}{@{\extracolsep{\fill}}l rrr rrr rrr}
\toprule
 & \multicolumn{3}{c}{\textsc{MoveToRegion}} & \multicolumn{3}{c}{\textsc{FixColour}} & \multicolumn{3}{c}{\textsc{MoveToCorner}} \\
\cmidrule(lr){2-4}\cmidrule(lr){5-7}\cmidrule(lr){8-10}
Method & Disc. & Cont. & Panda & Disc. & Cont. & Panda & Disc. & Cont. & Panda \\
\midrule
PPO\textsuperscript{*} & 0.91 & 0.82 & 0.92 & 0.93 & 0.63 & 0.92 & 0.63 & 0.42 & 0.12 \\
LAPO\textsuperscript{*} & 0.17 & 0.00 & 0.81 & 0.76 & 0.00 & 0.92 & 0.03 & 0.00 & 0.00 \\
\midrule
LABCO & \third{0.26} & \second{0.41} & 0.08 & \third{0.32} & \third{0.29} & \third{0.17} & \third{0.00} & \third{0.00} & \third{0.00} \\
GAIFO & \second{0.83} & \best{0.52} & 0.02 & \best{0.70} & \best{0.71} & \best{0.87} & \best{0.67} & \best{0.63} & \best{0.13} \\
SMODICE & \best{0.89} & \third{0.23} & 0.03 & \second{0.70} & \second{0.59} & \second{0.34} & \second{0.18} & \second{0.00} & \second{0.00} \\
\bottomrule
\end{tabular*}
\end{minipage}

\caption{\textbf{Learning performance across MIRACLE task--embodiment pairs.}
\textbf{Top:} learning curves on the nominal \textsc{Demo} distribution; rows denote target embodiments and columns denote tasks. \textsc{MakeLine} is a separate long-horizon stress condition. Lines are the mean over five training seeds and shaded bands are $\pm$1 standard error.
\textbf{Bottom:} normalised learning AUC for each core pair, mean over the same seeds. Disc. and Cont. denote the discrete mobile robot and the continuous differential-drive robot. Among the reward-free \ifo methods, the \best{best}, \second{second}, and \third{third} are shaded within each pair, and \textsc{MoveToRegion}/Panda is left unshaded because no reward-free method exceeds $0.10$ there. PPO\textsuperscript{*} and LAPO\textsuperscript{*} observe task reward and are uncoloured.}
\label{fig:miracle_results}
\end{figure*}

Performance on a single task and body provides only a partial view of an \ifo method. We therefore compare methods across the nine core task-embodiment pairs (Fig.~\ref{fig:miracle_results}) to examine how much a result on one pair indicates about another and which factors change it. We then evaluate the same policies under graded initial-state shifts to assess whether nominal performance remains informative, and finally examine training one policy across several pairs.

\subsection{Performance Across Tasks and Embodiments}
\label{sec:performance}
\begin{table*}[t]
\centering
\footnotesize
\caption{\textbf{Single-factor controls.} Learning AUC, mean $\pm$ Student-$t$ 95\% interval over five seeds (three for a, c, d, and the GAIFO benchmark), changing one factor of the benchmark setting; a--d at $\lambda=0.25$, e on \textsc{Demo}.}
\label{tab:controls}
\setlength{\tabcolsep}{4pt}
\begin{tabular}{@{}lllccl@{}}
\toprule
\textbf{Setting} & \textbf{Question} & \textbf{Change} & \textbf{Benchmark} & \textbf{Changed} & \\
\midrule
PPO\textsuperscript{*}, \textsc{MoveToCorner}/Panda & (a) Missing robot state? & $+$ joint states & $0.006\!\pm\!0.004$ & $0.047\!\pm\!0.188$ & \\
($2$M steps) & (b) Joint-position interface? & planar $+$ joint states & $0.006\!\pm\!0.004$ & $0.223\!\pm\!0.278$ & \\
\midrule
GAIFO, \textsc{MoveToRegion}/Panda & (c) Attention encoder? & feed-forward & $0.003\!\pm\!0.011$ & $0.000\!\pm\!0.000$ & \\
($1$M steps) & (d) Joint-position interface? & planar control & $0.003\!\pm\!0.011$ & $0.260\!\pm\!1.111$ & one of three seeds learns \\
\midrule
 & & & \textbf{Separate} & \textbf{Shared} & $\boldsymbol{\Delta}$ \textbf{[95\%]} \\
PPO\textsuperscript{*}, shared policy & (e) Smaller per-pair budget? & \textsc{MoveToRegion}/Disc. & $0.83\!\pm\!0.15$ & $0.49\!\pm\!0.31$ & $-0.35$ [$-0.64$, $-0.06$] \\
at matched interaction & & \textsc{MoveToRegion}/Panda & $0.93\!\pm\!0.05$ & $0.39\!\pm\!0.38$ & $-0.54$ [$-0.89$, $-0.19$] \\
 & & \textsc{FixColour}/Disc. & $0.91\!\pm\!0.07$ & $0.64\!\pm\!0.27$ & $-0.27$ [$-0.58$, $+0.04$] \\
 & & \textsc{FixColour}/Panda & $0.97\!\pm\!0.01$ & $0.91\!\pm\!0.13$ & $-0.06$ [$-0.19$, $+0.08$] \\
\bottomrule
\end{tabular}
\vspace{-8pt}
\end{table*}

Rankings measured on one task-embodiment pair carry only partially to the others. If one pair were representative of the others, methods would rank similarly on every pair; we test this by comparing, for every pair of the nine core cells, the Spearman correlation between the five methods' mean \textsc{Demo} learning AUCs. Across the $36$ cell pairs, the mean correlation is $0.41$ (95\% bootstrap interval $0.31$--$0.57$, resampling training seeds jointly across cells), against $0.00$ when method labels are shuffled within each cell, and it is higher between cells that share the task ($0.53$) or embodiment ($0.47$) than between cells that share neither ($0.31$). An ordering obtained for one pair therefore provides limited guidance for another, particularly when both the task and the body change. The aggregates in Table~\ref{tab:miracle-aggregates} hide this variation, since no method is best on every pair, although GAIFO has the highest reward-free aggregate learning AUC ($0.565$). Unlike PointMaze$\rightarrow$AntMaze, which left all methods near the floor, MIRACLE distinguishes methods while showing how their performance changes across tasks and bodies. Fig.~\ref{fig:miracle_results} shows the learning curves and learning AUC of each core pair; \textsc{MakeLine} is shown separately as a long-horizon stress condition and is excluded from the aggregates.

The partial agreement reflects difficulty that depends on the combination of task and body rather than on either alone. GAIFO, for example, reaches $0.87$ on \textsc{FixColour}/Panda but $0.02$ on \textsc{MoveToRegion}/Panda, and LAPO\textsuperscript{*} learns \textsc{MoveToRegion} and \textsc{FixColour} with the Panda but no task with the continuous body, while LABCO and SMODICE score at most $0.18$ on \textsc{MoveToCorner} for every body but reach $0.17$--$0.70$ on \textsc{FixColour}.

The largest such difference separates reward-based from reward-free learning on \textsc{MoveToRegion}/Panda. PPO\textsuperscript{*} and LAPO\textsuperscript{*} reach learning AUCs of $0.92$ and $0.81$, so the task is learnable with the Panda within the budget, whereas every reward-free method remains at or below $0.08$. One possible difficulty is the arm's joint-position control, which requires the learner to infer joint motions from demonstrations that describe only scene changes. Control experiments that change one factor at a time are consistent with this (Table~\ref{tab:controls}). For PPO\textsuperscript{*} on \textsc{MoveToCorner}/Panda, adding joint states to the policy input changes little (row a), whereas planar end-effector control, in which each action moves a target for the end effector in the plane, raises the AUC from $0.006$ to $0.223$ (row b), although a scripted controller solves the task through either interface. For GAIFO on \textsc{MoveToRegion}/Panda, a feed-forward policy encoder in place of the attention encoder does not improve learning (row c), whereas planar control lets one of three seeds learn (AUC $0.78$, row d). Because the planar interface changes the action dimension and adds inverse kinematics together, these controls attribute the difference to the interface as a whole.

Two further results qualify the aggregate comparison. First, the ordering obtained in the same embodiment does not carry over: LABCO has the highest reward-free learning AUC on PointMaze but the lowest reward-free aggregate on MIRACLE, and its AUC of $0.00$ on \textsc{MoveToCorner} for every body is consistent with the low object-interaction coverage of undirected exploration (Section~\ref{sec:coverage}). Second, reward-free methods lose performance before the end of training, with mean peak-final losses of $0.18$--$0.48$ against $0.17$ and $0.05$ for PPO\textsuperscript{*} and LAPO\textsuperscript{*} (Table~\ref{tab:miracle-aggregates}). An earlier checkpoint may therefore perform better, but the task score cannot be used to select it within the reward-free protocol, a difficulty shared with hyperparameter selection in imitation learning~\cite{Hussenot2021HP}.

\subsection{Robustness to Initial-State Shift}
\label{sec:robustness}

\begin{table}[t]
\centering
\small
\caption{\textbf{Object-interaction coverage.} Percentage of transitions in which a non-robot object moves by more than 2\,mm, in the demonstrations and under uniform random actions on each benchmark body and on the point-mass body used for physical deployment ($1{,}416$ \textsc{FixColour} and $1{,}896$ \textsc{MoveToCorner} demonstration transitions; 100 random-action episodes per pair on nominal resets, with fixed seeds). At 5\,mm the values change by at most 2.9 percentage points, except \textsc{MakeLine}/Panda, which falls from $28.2\%$ to $15.3\%$.}
\label{tab:coverage}
\begin{tabular}{@{}lccccc@{}}
\toprule
 & & \multicolumn{4}{c}{\textbf{Random actions}} \\
\cmidrule(lr){3-6}
\textbf{Task} & \textbf{Demos} & Disc. & Cont. & Panda & Point mass \\
\midrule
\textsc{MoveToRegion} & 0.0\% & 0.0\% & 0.0\% & 0.0\% & 0.0\% \\
\textsc{FixColour} & 22.1\% & 1.3\% & 0.8\% & 0.3\% & 1.0\% \\
\textsc{MoveToCorner} & 45.6\% & 4.7\% & 0.6\% & 0.0\% & 0.8\% \\
\textsc{MakeLine} & 46.6\% & 8.1\% & 3.5\% & 28.2\% & 5.1\% \\
\bottomrule
\end{tabular}
\vspace{-10pt}
\end{table}

\begin{figure*}[!t]
\centering
\includegraphics[width=\textwidth]{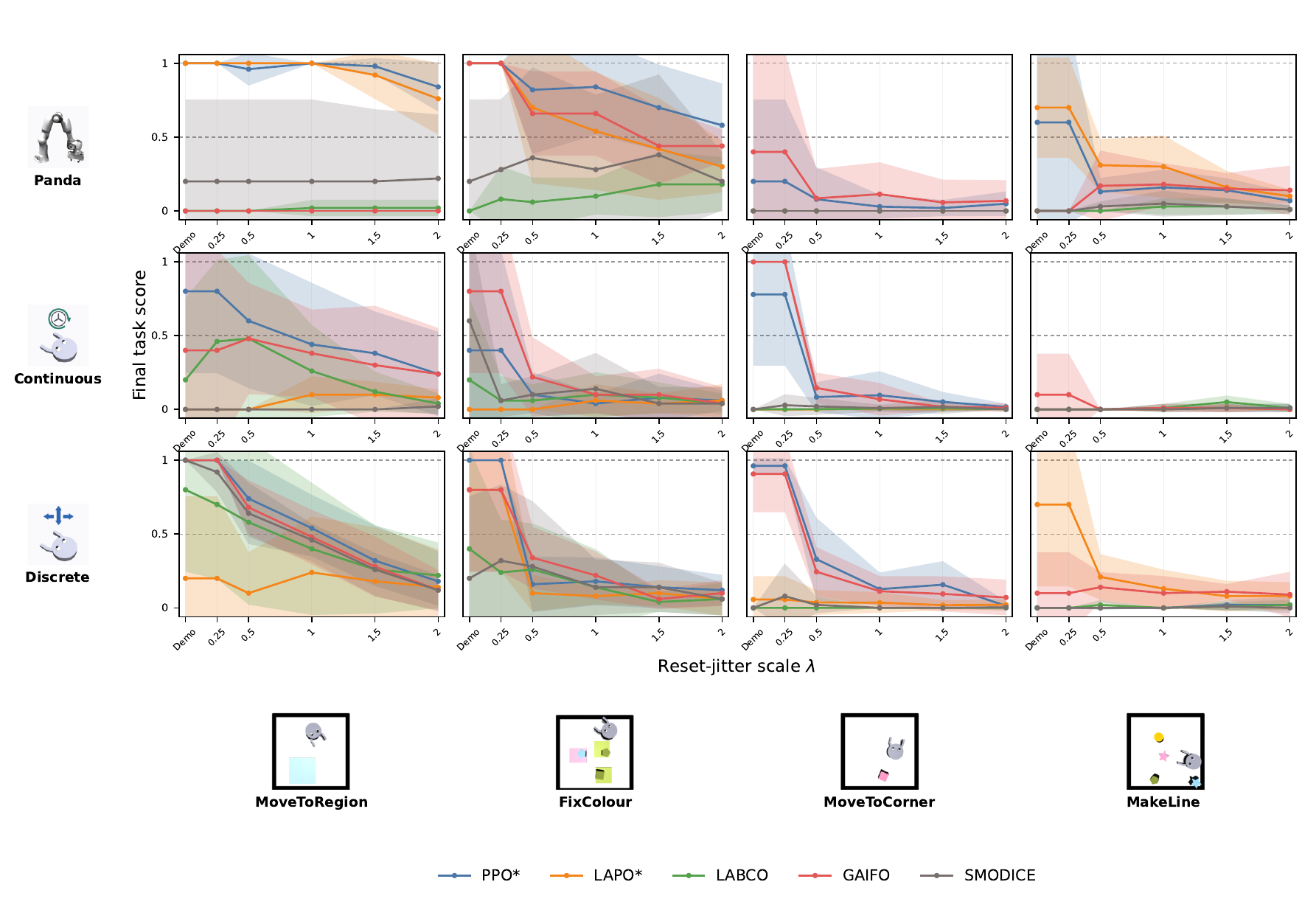}
\caption{\textbf{Performance under graded initial-state shift.}
The same \textsc{Demo}-trained policies are evaluated as \textsc{TestJitter} increases. Nominal and perturbed performance remain strongly associated under mild shift, but progressively diverge as the initial-state distribution moves farther from the demonstrations. Shaded bands are Student-$t$ 95\% intervals over five training seeds, and dashed guides mark task scores of $0.5$ and $1.0$. PPO\textsuperscript{*} and LAPO\textsuperscript{*} are reward-available references.}
\label{fig:dose_response}
\vspace{-2pt}
\end{figure*}

Nominal performance remains informative under mild initial-state shift but becomes less so as the shift grows. Demonstrations cover a narrow set of initial states, whereas deployment may begin from different scene configurations; we therefore evaluate the same \textsc{Demo}-trained policies across the \textsc{TestJitter} ladder without further training (Fig.~\ref{fig:dose_response}). Across core cells and seeds, the Spearman correlation between \textsc{Demo} and perturbed scores falls from $0.921$ at $\lambda=0.25$ to $0.797$ at $\lambda=0.5$, $0.714$ at $\lambda=1$, and $0.530$ at $\lambda=2$. Nominal scores therefore remain a reliable guide only near the demonstrated initial states on which the policies are trained.

Relative robustness should be interpreted alongside absolute performance, since retaining a large fraction of an already weak nominal score does not imply useful behaviour. At $\lambda=1$, LABCO's learning AUC is $66\%$ of its \textsc{Demo} learning AUC against $40\%$ for GAIFO, but its absolute learning AUC is lower ($0.11$ versus $0.22$). Over the whole ladder, PPO\textsuperscript{*} has the highest final-score $\mathrm{AUC}_{\lambda}$ ($0.429$), followed by GAIFO ($0.303$) and LAPO\textsuperscript{*} ($0.231$) (Table~\ref{tab:miracle-aggregates}).

\subsection{Object-Interaction Coverage}
\label{sec:coverage}

\begin{figure*}[!t]
\centering

\includegraphics[width=\textwidth]{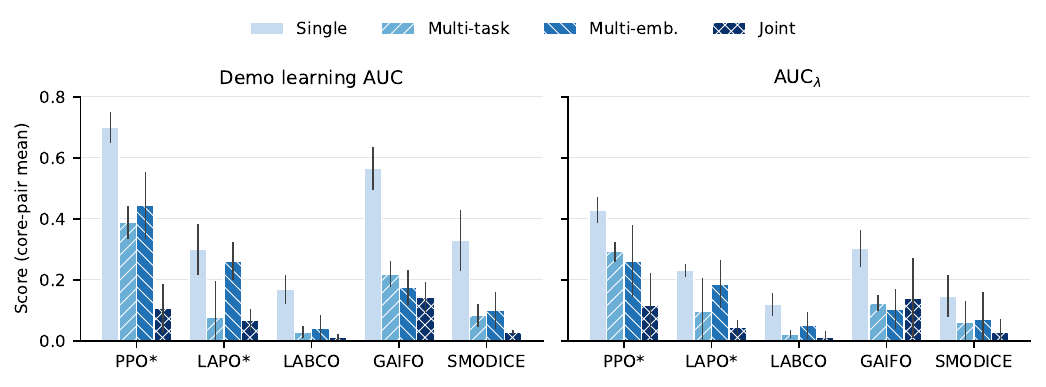}

\vspace{0.1em}

\begin{minipage}{\textwidth}
\centering
\small
\setlength{\tabcolsep}{3pt}
\begin{tabular}{lrrrrrrrr}
\toprule
 & \multicolumn{2}{c}{\textbf{Single}} & \multicolumn{2}{c}{\textbf{Multi-task}} & \multicolumn{2}{c}{\textbf{Multi-embodiment}} & \multicolumn{2}{c}{\textbf{Joint}} \\
\cmidrule(lr){2-3}\cmidrule(lr){4-5}\cmidrule(lr){6-7}\cmidrule(lr){8-9}
\textbf{Method} & Final & Peak--final & Final & Peak--final & Final & Peak--final & Final & Peak--final \\
\midrule
PPO\textsuperscript{*} & \(0.793\!\pm\!0.102\) & \(0.165\!\pm\!0.110\) & \(0.422\!\pm\!0.115\) & \(0.215\!\pm\!0.141\) & \(0.472\!\pm\!0.189\) & \(0.242\!\pm\!0.137\) & \(0.133\!\pm\!0.115\) & \(0.336\!\pm\!0.172\) \\
LAPO\textsuperscript{*} & \(0.340\!\pm\!0.099\) & \(0.052\!\pm\!0.074\) & \(0.089\!\pm\!0.151\) & \(0.167\!\pm\!0.123\) & \(0.291\!\pm\!0.072\) & \(0.050\!\pm\!0.083\) & \(0.067\!\pm\!0.076\) & \(0.111\!\pm\!0.169\) \\
\midrule
LABCO & \third{\(0.178\!\pm\!0.076\)} & \third{\(0.475\!\pm\!0.103\)} & \third{\(0.022\!\pm\!0.062\)} & \best{\(0.312\!\pm\!0.114\)} & \third{\(0.067\!\pm\!0.076\)} & \best{\(0.244\!\pm\!0.299\)} & \third{\(0.000\!\pm\!0.000\)} & \best{\(0.156\!\pm\!0.123\)} \\
GAIFO & \best{\(0.701\!\pm\!0.133\)} & \best{\(0.177\!\pm\!0.075\)} & \best{\(0.364\!\pm\!0.099\)} & \second{\(0.425\!\pm\!0.066\)} & \best{\(0.236\!\pm\!0.162\)} & \second{\(0.255\!\pm\!0.132\)} & \best{\(0.245\!\pm\!0.180\)} & \second{\(0.249\!\pm\!0.229\)} \\
SMODICE & \second{\(0.244\!\pm\!0.151\)} & \second{\(0.456\!\pm\!0.095\)} & \second{\(0.067\!\pm\!0.123\)} & \third{\(0.533\!\pm\!0.208\)} & \second{\(0.089\!\pm\!0.115\)} & \third{\(0.467\!\pm\!0.146\)} & \second{\(0.044\!\pm\!0.123\)} & \third{\(0.415\!\pm\!0.202\)} \\

\bottomrule
\end{tabular}
\end{minipage}

\caption{\textbf{Performance of single and shared policies.}
\textbf{Top:} \textsc{Demo} learning AUC (left) and $\mathrm{AUC}_{\lambda}$ (right) over the nine core task-embodiment pairs, for one policy per pair (Single) and for one policy shared across tasks (Multi-task), bodies (Multi-emb.), or all pairs (Joint). Bars are means and whiskers are Student-$t$ 95\% intervals over five training seeds, after averaging the nine pairs within each seed.
\textbf{Bottom:} final score and peak-final loss, mean $\pm$ Student-$t$ 95\% intervals over the same seeds and pairs; \textsc{MakeLine} is excluded. Single-regime values are those of Table~\ref{tab:miracle-aggregates}. PPO\textsuperscript{*} and LAPO\textsuperscript{*} are reward-available references.}
\label{fig:regimes}
\vspace{-10pt}
\end{figure*}

Undirected interaction rarely produces the object motion that the demonstrations contain. This matters for action-labelling methods such as LABCO, which fit an inverse model on their own interaction and use it to label the demonstrations~\cite{Torabi2018BCO}. In the demonstrations, an object moves in $22.1\%$ of \textsc{FixColour} and $45.6\%$ of \textsc{MoveToCorner} transitions, whereas uniform random actions, as in early undirected exploration, move one in at most $1.3\%$ and $4.7\%$ of transitions on any body (Table~\ref{tab:coverage}), at least $17$ and $9$ times less often. This frequency captures one aspect of interaction coverage rather than full transition support. The mismatch is consistent with LABCO's learning AUC of $0.00$ on \textsc{MoveToCorner} for every body, although its partial success on \textsc{FixColour} ($0.17$--$0.32$) shows that coverage is not the only factor.

\subsection{Shared-Policy Regimes}
\label{sec:shared_regimes}

\begin{figure*}[p]
\centering
\includegraphics[width=0.78\textwidth]{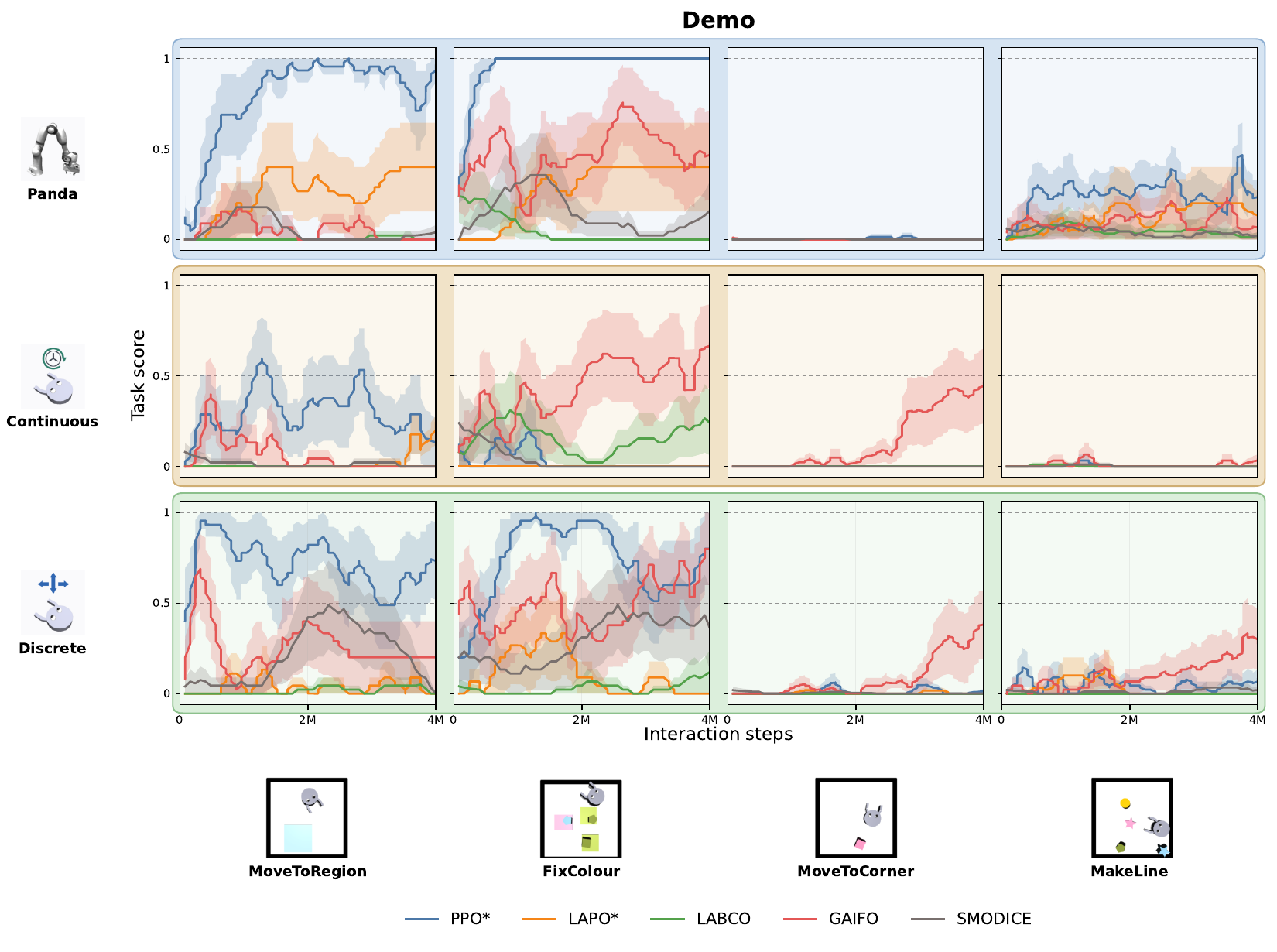}

\vspace{0.3em}

\includegraphics[width=0.78\textwidth]{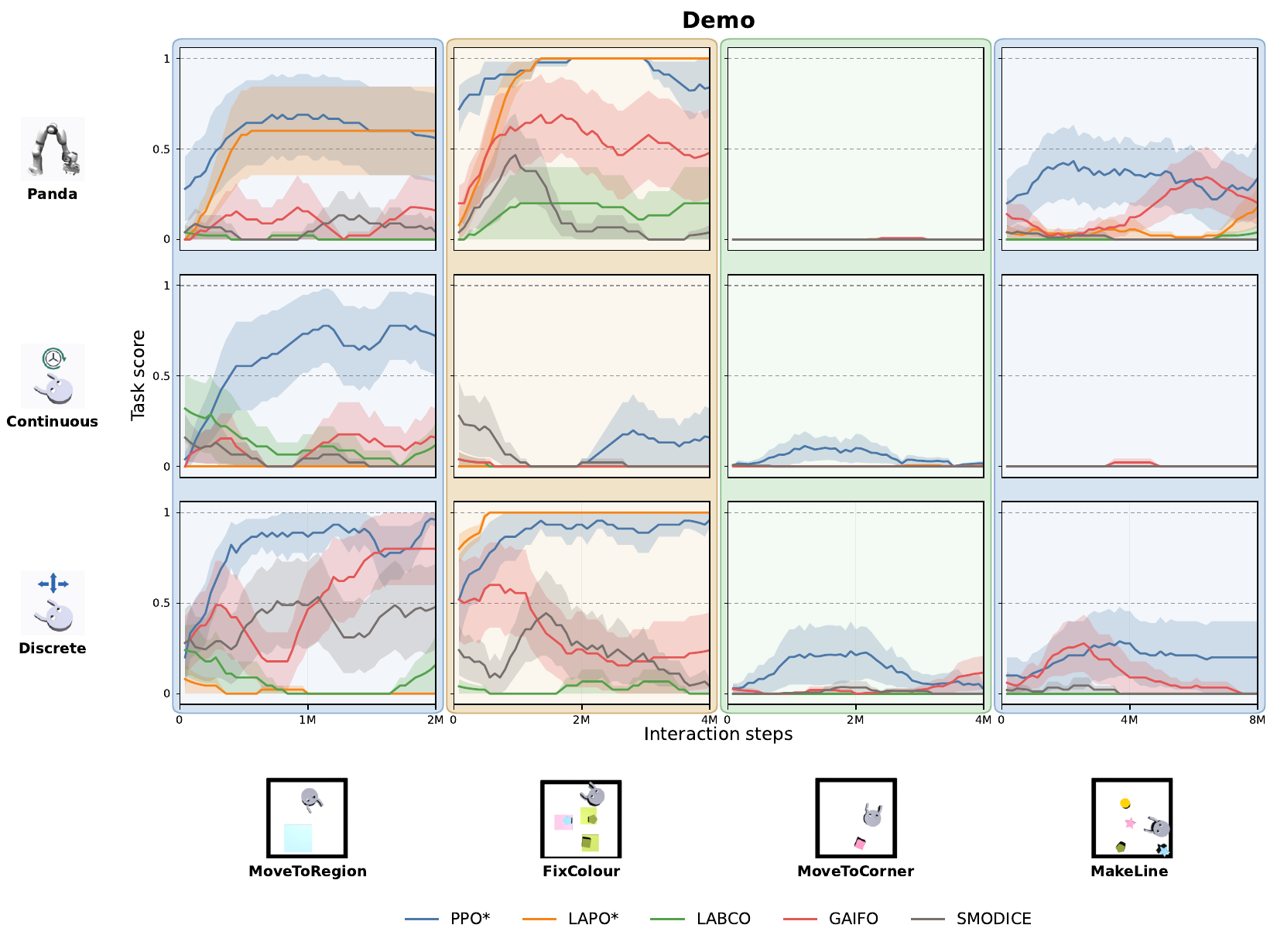}
\caption{\textbf{Learning curves of multi-task and multi-embodiment training.} \textbf{Top:} one policy per embodiment trained over the four tasks. \textbf{Bottom:} one policy per task trained over the three embodiments. Rows denote target embodiments and columns denote tasks, as in Fig.~\ref{fig:miracle_results}; the horizontal axis is the interaction of the shared policy, and tinted bands mark the panels covered by one shared policy. Lines are the mean over five training seeds and shaded bands are $\pm$1 standard error. Per-pair learning AUCs are given in Fig.~\ref{fig:curves_joint}. PPO\textsuperscript{*} and LAPO\textsuperscript{*} observe task reward.}
\label{fig:curves_shared}
\vspace{-8pt}
\end{figure*}

\begin{figure*}[p]
\centering
\includegraphics[width=0.78\textwidth]{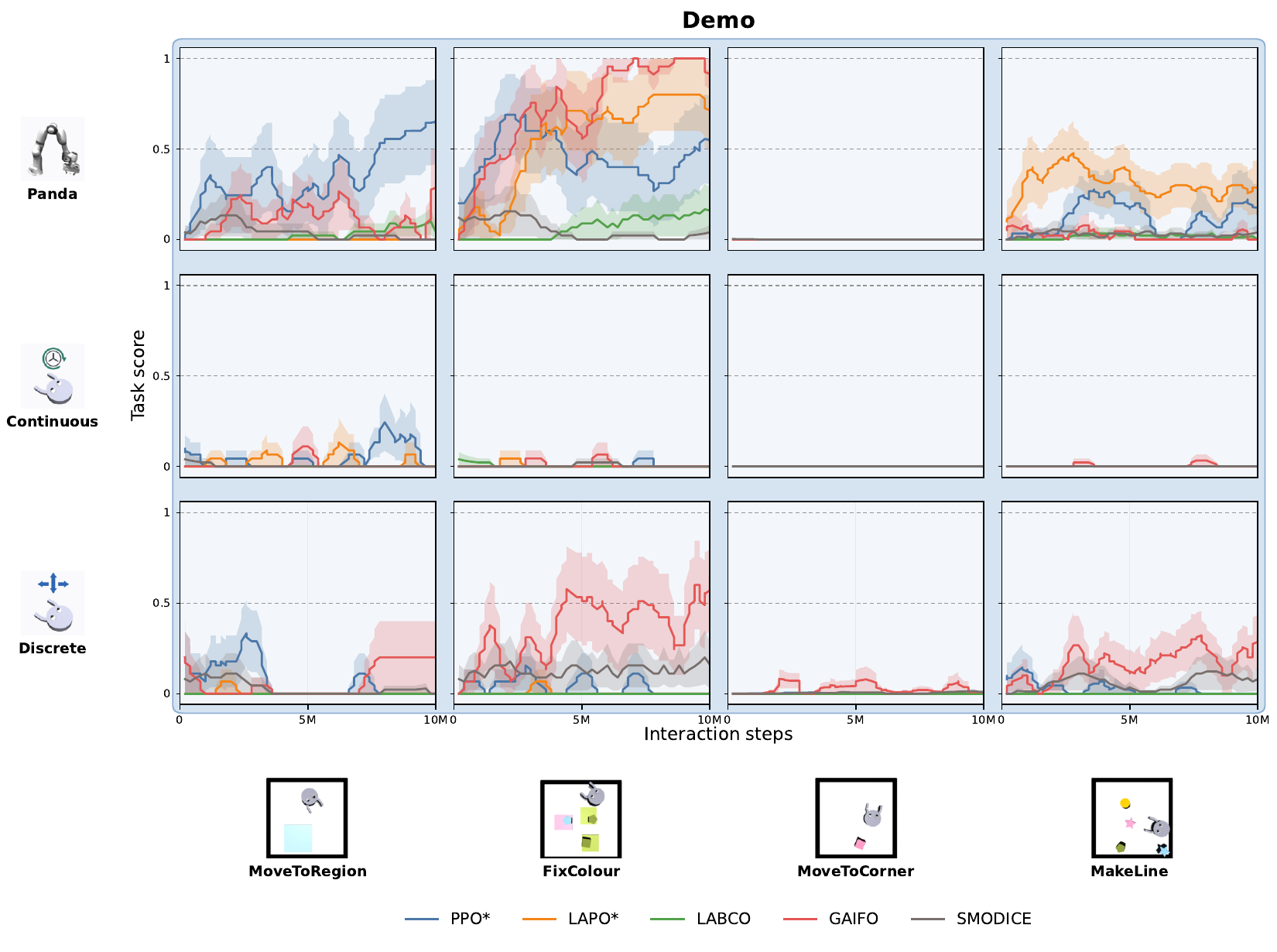}

\vspace{0.4em}

\begin{minipage}{\textwidth}
\centering
{\scriptsize
\renewcommand{\arraystretch}{0.95}
\setlength{\tabcolsep}{2pt}
\begin{tabular}{@{}p{1.9cm}*{9}{>{\centering\arraybackslash}p{1.45cm}}@{}}
\multicolumn{10}{@{}l}{\textbf{(a) Multi-task}} \\
\toprule
 & \multicolumn{3}{c}{\textsc{MoveToRegion}} & \multicolumn{3}{c}{\textsc{FixColour}} & \multicolumn{3}{c}{\textsc{MoveToCorner}} \\
\cmidrule(lr){2-4}\cmidrule(lr){5-7}\cmidrule(lr){8-10}
Method & Disc. & Cont. & Panda & Disc. & Cont. & Panda & Disc. & Cont. & Panda \\
\midrule
PPO\textsuperscript{*} & \cellcolor{groupgreen}0.70 & \cellcolor{groupsand}0.29 & \cellcolor{groupblue}0.79 & \cellcolor{groupgreen}0.71 & \cellcolor{groupsand}0.03 & \cellcolor{groupblue}0.95 & \cellcolor{groupgreen}0.01 & \cellcolor{groupsand}0.00 & \cellcolor{groupblue}0.00 \\
LAPO\textsuperscript{*} & \cellcolor{groupgreen}0.04 & \cellcolor{groupsand}0.02 & \cellcolor{groupblue}0.26 & \cellcolor{groupgreen}0.10 & \cellcolor{groupsand}0.00 & \cellcolor{groupblue}0.28 & \cellcolor{groupgreen}0.00 & \cellcolor{groupsand}0.00 & \cellcolor{groupblue}0.00 \\
LABCO & \cellcolor{groupgreen}0.02 & \cellcolor{groupsand}0.00 & \cellcolor{groupblue}0.00 & \cellcolor{groupgreen}0.03 & \cellcolor{groupsand}0.16 & \cellcolor{groupblue}0.05 & \cellcolor{groupgreen}0.00 & \cellcolor{groupsand}0.00 & \cellcolor{groupblue}0.00 \\
GAIFO & \cellcolor{groupgreen}\textbf{0.25} & \cellcolor{groupsand}0.06 & \cellcolor{groupblue}0.05 & \cellcolor{groupgreen}\textbf{0.48} & \cellcolor{groupsand}\textbf{0.42} & \cellcolor{groupblue}\textbf{0.47} & \cellcolor{groupgreen}0.08 & \cellcolor{groupsand}\textbf{0.14} & \cellcolor{groupblue}0.00 \\
SMODICE & \cellcolor{groupgreen}0.21 & \cellcolor{groupsand}0.01 & \cellcolor{groupblue}0.05 & \cellcolor{groupgreen}0.29 & \cellcolor{groupsand}0.03 & \cellcolor{groupblue}0.14 & \cellcolor{groupgreen}0.00 & \cellcolor{groupsand}0.00 & \cellcolor{groupblue}0.00 \\
\bottomrule
\end{tabular}
}
\end{minipage}

\vspace{0.5em}

\begin{minipage}{\textwidth}
\centering
{\scriptsize
\renewcommand{\arraystretch}{0.95}
\setlength{\tabcolsep}{2pt}
\begin{tabular}{@{}p{1.9cm}*{9}{>{\centering\arraybackslash}p{1.45cm}}@{}}
\multicolumn{10}{@{}l}{\textbf{(b) Multi-embodiment}} \\
\toprule
 & \multicolumn{3}{c}{\textsc{MoveToRegion}} & \multicolumn{3}{c}{\textsc{FixColour}} & \multicolumn{3}{c}{\textsc{MoveToCorner}} \\
\cmidrule(lr){2-4}\cmidrule(lr){5-7}\cmidrule(lr){8-10}
Method & Disc. & Cont. & Panda & Disc. & Cont. & Panda & Disc. & Cont. & Panda \\
\midrule
PPO\textsuperscript{*} & \cellcolor{groupblue}0.79 & \cellcolor{groupblue}0.60 & \cellcolor{groupblue}0.58 & \cellcolor{groupsand}0.87 & \cellcolor{groupsand}0.07 & \cellcolor{groupsand}0.91 & \cellcolor{groupgreen}0.13 & \cellcolor{groupgreen}0.05 & \cellcolor{groupgreen}0.00 \\
LAPO\textsuperscript{*} & \cellcolor{groupblue}0.01 & \cellcolor{groupblue}0.00 & \cellcolor{groupblue}0.51 & \cellcolor{groupsand}0.97 & \cellcolor{groupsand}0.00 & \cellcolor{groupsand}0.86 & \cellcolor{groupgreen}0.00 & \cellcolor{groupgreen}0.00 & \cellcolor{groupgreen}0.00 \\
LABCO & \cellcolor{groupblue}0.06 & \cellcolor{groupblue}\textbf{0.12} & \cellcolor{groupblue}0.01 & \cellcolor{groupsand}0.03 & \cellcolor{groupsand}0.00 & \cellcolor{groupsand}0.15 & \cellcolor{groupgreen}0.00 & \cellcolor{groupgreen}0.00 & \cellcolor{groupgreen}0.00 \\
GAIFO & \cellcolor{groupblue}\textbf{0.51} & \cellcolor{groupblue}0.10 & \cellcolor{groupblue}0.10 & \cellcolor{groupsand}\textbf{0.31} & \cellcolor{groupsand}0.00 & \cellcolor{groupsand}\textbf{0.52} & \cellcolor{groupgreen}0.03 & \cellcolor{groupgreen}0.00 & \cellcolor{groupgreen}0.00 \\
SMODICE & \cellcolor{groupblue}0.39 & \cellcolor{groupblue}0.04 & \cellcolor{groupblue}0.06 & \cellcolor{groupsand}0.21 & \cellcolor{groupsand}0.04 & \cellcolor{groupsand}0.13 & \cellcolor{groupgreen}0.01 & \cellcolor{groupgreen}0.00 & \cellcolor{groupgreen}0.00 \\
\bottomrule
\end{tabular}
}
\end{minipage}

\vspace{0.5em}

\begin{minipage}{\textwidth}
\centering
{\scriptsize
\renewcommand{\arraystretch}{0.95}
\setlength{\tabcolsep}{2pt}
\begin{tabular}{@{}p{1.9cm}*{9}{>{\centering\arraybackslash}p{1.45cm}}@{}}
\multicolumn{10}{@{}l}{\textbf{(c) Joint}} \\
\toprule
 & \multicolumn{3}{c}{\textsc{MoveToRegion}} & \multicolumn{3}{c}{\textsc{FixColour}} & \multicolumn{3}{c}{\textsc{MoveToCorner}} \\
\cmidrule(lr){2-4}\cmidrule(lr){5-7}\cmidrule(lr){8-10}
Method & Disc. & Cont. & Panda & Disc. & Cont. & Panda & Disc. & Cont. & Panda \\
\midrule
PPO\textsuperscript{*} & \cellcolor{groupblue}0.07 & \cellcolor{groupblue}0.05 & \cellcolor{groupblue}0.35 & \cellcolor{groupblue}0.04 & \cellcolor{groupblue}0.00 & \cellcolor{groupblue}0.44 & \cellcolor{groupblue}0.00 & \cellcolor{groupblue}0.00 & \cellcolor{groupblue}0.00 \\
LAPO\textsuperscript{*} & \cellcolor{groupblue}0.00 & \cellcolor{groupblue}0.03 & \cellcolor{groupblue}0.00 & \cellcolor{groupblue}0.00 & \cellcolor{groupblue}0.00 & \cellcolor{groupblue}0.55 & \cellcolor{groupblue}0.00 & \cellcolor{groupblue}0.00 & \cellcolor{groupblue}0.00 \\
LABCO & \cellcolor{groupblue}0.00 & \cellcolor{groupblue}0.00 & \cellcolor{groupblue}0.02 & \cellcolor{groupblue}0.00 & \cellcolor{groupblue}0.00 & \cellcolor{groupblue}0.06 & \cellcolor{groupblue}0.00 & \cellcolor{groupblue}0.00 & \cellcolor{groupblue}0.00 \\
GAIFO & \cellcolor{groupblue}0.06 & \cellcolor{groupblue}0.01 & \cellcolor{groupblue}\textbf{0.11} & \cellcolor{groupblue}\textbf{0.34} & \cellcolor{groupblue}0.01 & \cellcolor{groupblue}\textbf{0.71} & \cellcolor{groupblue}0.03 & \cellcolor{groupblue}0.00 & \cellcolor{groupblue}0.00 \\
SMODICE & \cellcolor{groupblue}0.03 & \cellcolor{groupblue}0.00 & \cellcolor{groupblue}0.04 & \cellcolor{groupblue}0.12 & \cellcolor{groupblue}0.00 & \cellcolor{groupblue}0.05 & \cellcolor{groupblue}0.00 & \cellcolor{groupblue}0.00 & \cellcolor{groupblue}0.00 \\
\bottomrule
\end{tabular}
}
\end{minipage}
\caption{\textbf{Joint training and per-pair learning AUC of the shared regimes.} \textbf{Top:} \textsc{Demo} learning curves of one policy trained over all twelve task-embodiment pairs, shown as in Fig.~\ref{fig:curves_shared}. \textbf{Bottom:} normalised learning AUC for each core pair under (a) multi-task, (b) multi-embodiment, and (c) joint training, mean over five training seeds. Tints follow the grids: cells of the same tint are produced by one shared policy. Bold marks the best reward-free method on a pair when it exceeds $0.10$. PPO\textsuperscript{*} and LAPO\textsuperscript{*} observe task reward.}
\label{fig:curves_joint}
\vspace{-8pt}
\end{figure*}

Method rankings across separate policies may differ when a single policy serves multiple tasks or robots.
MIRACLE also trains one policy across several pairs (Fig.~\ref{fig:regimes}), conditioned on the task and embodiment embeddings, as in multi-task and multi-robot policies~\cite{Brohan2023OpenX,Huang2020SMP}. We consider three regimes: one policy per body across the four tasks (multi-task), one policy per task across the three bodies (multi-embodiment), and one policy across all twelve pairs (joint). Each regime trains the same five methods with five seeds; in each collection round, the shared policy acts on one pair, visiting the pairs in a shuffled cycle. Reward-free methods use the corresponding task demonstrations, and every pair is evaluated using the same protocol as in separate-policy training. With the budgets of Section~\ref{sec:miracle}, most pairs receive less interaction than when trained alone, and the shared networks use three or four hidden layers rather than two. The comparison therefore evaluates the regimes as configured, not the effect of sharing a policy at matched interaction. A separate control matches both the per-pair interaction and the network for PPO\textsuperscript{*} on four pairs (Table~\ref{tab:controls}, row e). On \textsc{MoveToRegion} with the Panda and the discrete robot, the shared policy remains below separate policies, with paired differences of $-0.54$ and $-0.35$ whose 95\% intervals exclude zero, whereas on \textsc{FixColour} ($-0.27$ and $-0.06$) the intervals include zero. This control does not identify the cause of the loss and does not cover the reward-free methods.

Under the configured shared regimes, the aggregate score of every method is lower than with separate policies, although some individual pairs improve (Fig.~\ref{fig:regimes}). PPO\textsuperscript{*} falls from a \textsc{Demo} learning AUC of $0.699$ to between $0.105$ and $0.443$ across regimes, and GAIFO remains the strongest reward-free method in every regime, while LABCO and SMODICE stay below $0.10$. For PPO\textsuperscript{*} on the reaching pairs, the matched control shows that this loss is not explained by the smaller budget and the different network alone. Single-pair results therefore do not carry directly to shared policies.

How much a method loses depends on what is shared. Multi-task training broadly preserves the performance pattern across embodiments seen with separate policies, at lower reward-free scores (Fig.~\ref{fig:curves_shared}, top): the continuous body remains the hardest for PPO\textsuperscript{*}, and GAIFO again leads among the reward-free methods on every \textsc{FixColour} pair. Under multi-embodiment training, LAPO\textsuperscript{*} keeps most of its single-regime AUC ($0.262$ against $0.299$) and reproduces its body profile, reaching $0.97$ and $0.86$ on \textsc{FixColour} with the discrete body and the Panda but $0.00$ with the continuous body (Fig.~\ref{fig:curves_shared}, bottom), whereas it falls to $0.078$ when one policy covers the four tasks. This is consistent with LAPO\textsuperscript{*} learning a latent action space~\cite{Schmidt2024LAPO} that a body-conditioned decoder maps to each body's controls, so that one latent policy can serve several bodies, although the experiment does not isolate that mechanism. GAIFO instead retains slightly more under multi-task than multi-embodiment training ($39\%$ against $31\%$ of its single-regime AUC).

The per-pair learning AUCs of all three regimes (Fig.~\ref{fig:curves_joint}) show three further patterns. Joint training leaves five of the nine core pairs below $0.05$ for every method, with the remaining performance concentrated on the Panda (Fig.~\ref{fig:curves_joint}, top), so joint training can retain useful performance on individual pairs but not consistently across them. \textsc{MoveToCorner} stays at or below a learning AUC of $0.14$ for every method and body, although PPO\textsuperscript{*} and GAIFO reach $0.63$ and $0.67$ with the discrete body when trained on that pair alone; because the shared regimes also reduce interaction on this task, these experiments do not separate the smaller budget from interference between pairs. Method rankings again agree only partially, with mean correlations of $0.49$, $0.31$, and $0.24$ under multi-task, multi-embodiment, and joint training ($0.48$ over the four joint pairs not at the floor). The agreement between nominal and perturbed scores again falls with the perturbation scale, from $0.79$, $0.84$, and $0.89$ at $\lambda=0.25$ to $0.47$, $0.58$, and $0.54$ at $\lambda=2$ under multi-task, multi-embodiment, and joint training, although many cells score zero at every $\lambda$ and these ties contribute to the correlations.

Checkpoint selection becomes harder in the shared regimes, with reward-free peak-final losses of $0.156$--$0.533$ (Fig.~\ref{fig:regimes}, bottom). These losses are not explained by a consistent late decline in the mean learning curves, which change little in the second half of training: GAIFO's mean \textsc{Demo} score still rises in every shared regime, and the other methods change by at most $0.06$. They are instead consistent with variation between checkpoints, including declines within individual runs, and the peak, a maximum over 50 evaluations, is biased upward.

\section{MIRACLE-Real: Physical Evaluation}
\label{sec:real_world}

We next test whether the simulated task performance remains informative on hardware, where perception, contact, control, and reset conditions can differ from those in simulation. We evaluate policies trained in simulation and deployed on a Franka robot arm for contact-free reaching (\textsc{MoveToRegion}) and object interaction (\textsc{FixColour}).

\begin{figure*}[!t]
\centering
\vspace{-5pt}
\includegraphics[width=0.95\textwidth]{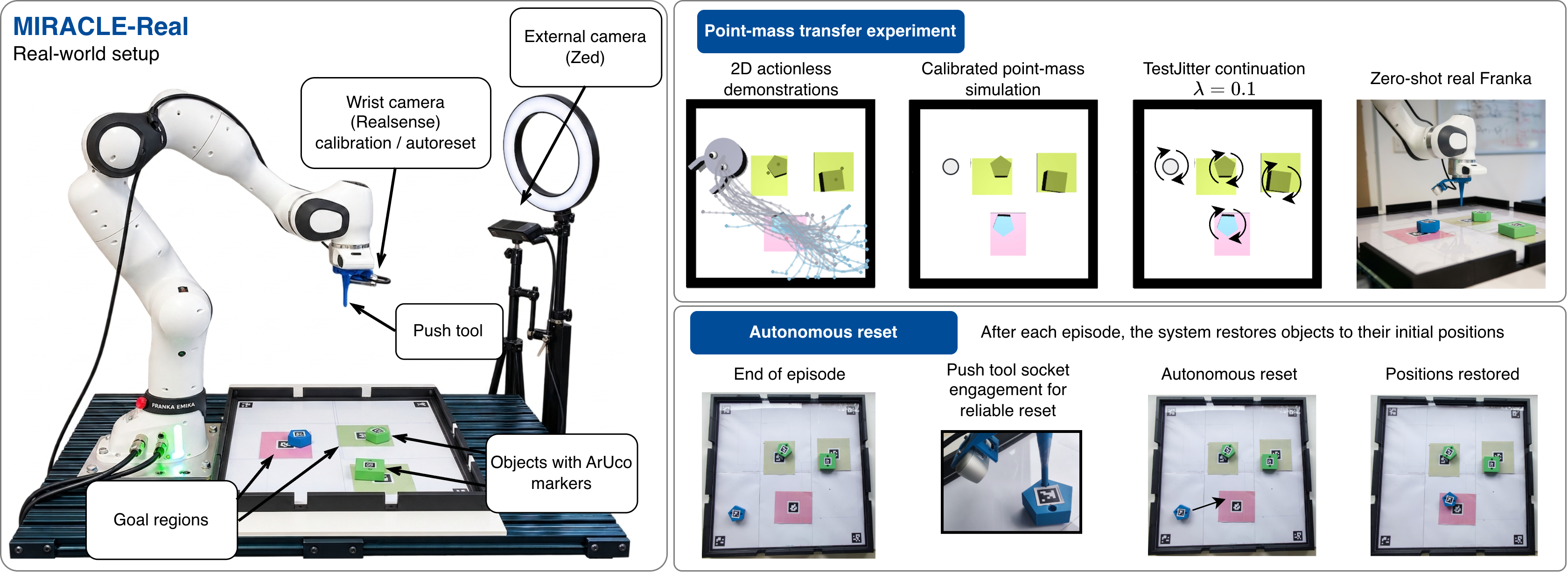}

\vspace{0.25em}

{\scriptsize
\renewcommand{\arraystretch}{1.06}
\setlength{\tabcolsep}{5.5pt}
\resizebox{0.98\textwidth}{!}{%
\begin{tabular}{lccccccc}
\toprule
&
\multicolumn{5}{c}{\textsc{MoveToRegion}}
&
\multicolumn{2}{c}{\textsc{FixColour} score $\uparrow$}
\\
\cmidrule(lr){2-6}
\cmidrule(lr){7-8}

\textbf{Method}
&
\textbf{Score} $\uparrow$
&
\multicolumn{2}{c}{\textbf{Terminal} $\uparrow$}
&
\multicolumn{2}{c}{\textbf{Dwell} $\uparrow$}
&
\textbf{Demo}
&
\textbf{TJ}
\\
&
\textbf{both}
&
\textbf{Demo}
&
\textbf{TJ}
&
\textbf{Demo}
&
\textbf{TJ}
&
&
\\
\midrule

PPO\textsuperscript{*}
& $30/30$
& $14/30$
& $27/30$
& $0.40\pm0.06$
& $0.54\pm0.05$
& $15/30$
& $4/30$
\\

LAPO\textsuperscript{*}
& $30/30$
& $0/30$
& $0/30$
& $0.07\pm0.01$
& $0.18\pm0.04$
& $11/30$
& $13/30$
\\

LABCO
& $30/30$
& $24/30$
& $30/30$
& $0.74\pm0.01$
& $0.76\pm0.00$
& $11/30$
& $9/30$
\\

GAIFO
& $30/30$
& $10/30$
& $30/30$
& $0.57\pm0.07$
& $0.80\pm0.00$
& $2/30$
& $4/30$
\\

SMODICE
& $30/30$
& $30/30$
& $13/30$
& $0.75\pm0.03$
& $0.41\pm0.06$
& $2/30$
& $2/30$
\\

\bottomrule
\end{tabular}%
}
}

\vspace{0.2em}

\caption{\textbf{MIRACLE-Real setup and physical evaluation.}
\textbf{Left:} Franka robot arm with external scene camera, wrist camera, push tool, goal regions, and ArUco-marked objects.
\textbf{Top right:} policies are trained in the calibrated point-mass simulation, optionally continued under \textsc{TestJitter} ($\lambda=0.1$), and deployed zero-shot on the Franka robot arm.
\textbf{Bottom right:} autonomous object reset between episodes.
\textbf{Table:} results over three independent training seeds and ten physical trials per seed. TJ denotes simulation-only \textsc{TestJitter} continuation. For \textsc{MoveToRegion}, score records whether the policy reaches the region at least once, terminal records whether it ends inside, and dwell measures the fraction of the episode spent inside; all three use the same recorded trajectories. Binary outcomes are counts out of thirty trials per method and condition. Dwell is the mean with a normal 95\% interval over per-trial fractions. PPO\textsuperscript{*} and LAPO\textsuperscript{*} observe task reward.}
\label{fig:real_world_setup}
\vspace{-10pt}
\end{figure*}

\subsection{System and Evaluation Protocol}

MIRACLE-Real uses a $550\times550$\,mm planar arena with a Franka Panda robot arm~\cite{Haddadin2022Franka} (Fig.~\ref{fig:real_world_setup}). An external ZED camera provides observations, a wrist-mounted RealSense supports calibration and reset, and a 3D-printed push tool manipulates ArUco-marked objects. The system preserves MIRACLE's task-level observation interface and scoring rules, while autonomous reset returns displaced objects between episodes.

The physical state reaches the policy through the same entity representation as in simulation. Four fixed ArUco markers~\cite{GarridoJurado2014ArUco} define the arena frame; the external camera's pose is estimated from them by a perspective-n-point solver~\cite{Collins2014IPPE}, and each object marker is back-projected to its own height plane, which removes the parallax of raised markers. The robot position is obtained from forward kinematics, and a wrist-camera robot-world hand-eye calibration~\cite{Shah2013RobotWorld} relates the arena frame to the robot base. At every step, the measured object and robot poses, together with the goal regions detected at initialisation, are written into the MuJoCo~\cite{Todorov2012MuJoCo} scene of the corresponding MIRACLE task, which is updated by forward kinematics without advancing its dynamics, and the simulation scorer evaluates the resulting state. Physical and simulated scores are therefore computed by the same code.

We train policies in a point-mass simulation whose task and action interfaces match those used on the Franka robot arm. An action $a_t\in[-1,1]^2$ moves a persistent target $g_{t+1}=\operatorname{clip}(g_t+0.1\,a_t,-0.9,0.9)$ in normalised arena coordinates, corresponding to a workspace of $\pm247.5$\,mm, and the simulated point mass and the physical end effector both track this target. The simulation also shares the physical system's object-centric observation interface, scoring rules, and pusher and object geometry. On hardware, a Cartesian servo commands $v_t=\operatorname{sat}_{v_{\max}}[k_p(g_{t+1}-p_t)]$, with $g$ and $p$ in metres in the arena frame, $k_p=1.25\,\mathrm{s}^{-1}$, $v_{\max}=0.10$\,m/s, an acceleration limit of $1.0$\,m/s$^2$, and $0.4$\,s per action. The simulated pusher has the same $7.5$\,mm diameter as the physical pin. Following system-identification practice in simulation-to-real transfer~\cite{Tan2018SimToReal}, we calibrate the simulated actuator damping by repeatedly applying the same action at the limits of its range in simulation and on the arm, without a learned policy, and comparing pusher positions at corresponding steps. After calibration, mean displacement is $33.9$\,mm per step in simulation and $33.7$\,mm on hardware, with a mean position discrepancy of $0.9$\,mm and an RMS discrepancy of $1.1$\,mm.

Because manual scene restoration limits repeated real-world trials~\cite{Sharma2022EARL}, autonomous reset uses the push tool itself. Each object carries two tapered sockets $35$\,mm apart. After measuring the scene, the arm probes the object's top surface, lowers the pin into a socket, drags the object to its nominal position, lifts clear, and measures the object again, rejecting a drag that did not move it. The reset commands object positions only and does not restore their yaw. Physical resets are therefore treated as draws from the realised reset distribution rather than as replays of the simulated initial state, and the achieved reset state is recorded for every trial. Cartesian commands are clipped to an interior workspace, the tool remains approximately flange-down, and its height is bounded above the play surface. Hardware and perception faults are logged separately from task scores; none occurred in the reported trials.

For each method and task, we train three independent seeds for 200K interactions on the nominal \textsc{Demo} distribution, then continue each checkpoint for another 200K interactions under mild \textsc{TestJitter} ($\lambda=0.1$), a limited form of domain randomisation~\cite{Tobin2017DR}. We deploy both checkpoints from each seed with fixed weights and evaluate each in ten episodes, yielding thirty trials per method, task, and training condition. Binary outcomes are counts out of thirty. Wilson intervals describe episode-level uncertainty for the deployed checkpoints. All evaluations are zero-shot, without on-robot updates.

The evaluation comprises $600$ physical trials over five methods, two tasks, and three seeds, with ten trials per checkpoint. Each trial takes approximately $47$\,s including autonomous reset, or $7.9$\,h of robot operation in total. A further $120$ trials deploy PPO\textsuperscript{*} and GAIFO on \textsc{MoveToCorner} as a physical stress condition.

\subsection{Results}
\label{sec:real_results}

\begin{figure*}[!t]
\centering
\includegraphics[width=\textwidth]{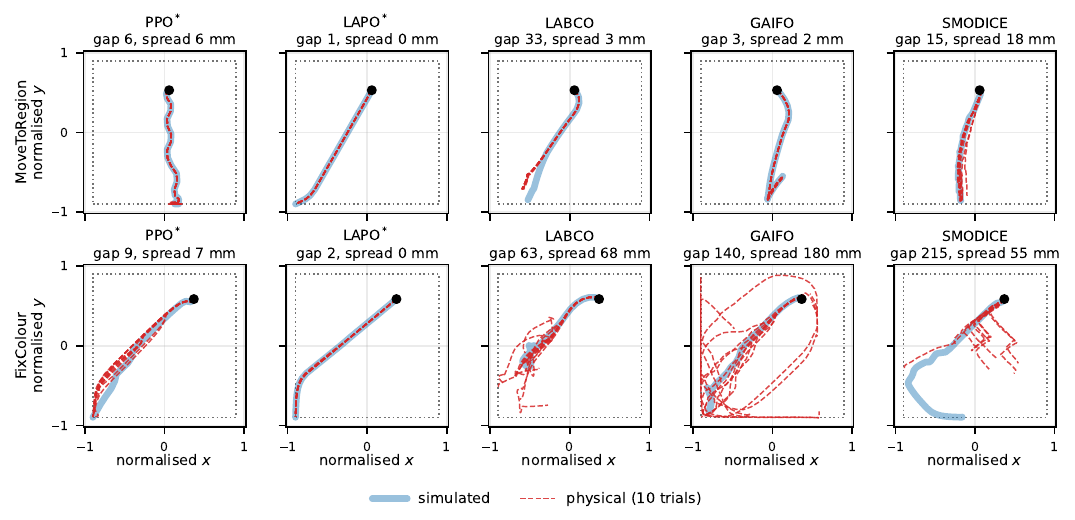}
\caption{\textbf{Simulated and physical trajectories of the deployed checkpoints.}
Robot paths of the seed-0 \textsc{Demo} checkpoint of each method on \textsc{MoveToRegion} (top) and \textsc{FixColour} (bottom). Blue denotes the simulated rollout with deterministic policy actions; red dashed lines show ten physical trials. Black markers indicate starts, and dotted squares mark the arena boundary. Gap is the mean simulation-to-physical path distance; spread is the mean pairwise distance between physical trials, both evaluated at corresponding steps. Every checkpoint shown succeeds in all ten simulated rollouts. Simulated and physical paths agree on \textsc{MoveToRegion} and for the reward-available references on \textsc{FixColour}, whereas the reward-free \textsc{FixColour} paths depart from simulation (Table~\ref{tab:reset_sensitivity}). PPO\textsuperscript{*} and LAPO\textsuperscript{*} observe task reward.}
\label{fig:sim_real_trajectories}
\vspace{-10pt}
\end{figure*}

Physical transfer differs between the two evaluated tasks, so we examine them in turn. On \textsc{MoveToRegion}, every method reaches the target at least once in all thirty physical trials (Fig.~\ref{fig:real_world_setup}), and the trajectories in Fig.~\ref{fig:sim_real_trajectories} show that the simulation also reproduces the reaching paths. We read each simulation-to-physical gap against the spread among repeated physical trials of the same checkpoint, so that a gap much larger than the spread indicates a repeatable departure rather than trial-to-trial variation. Four methods have gaps of at most $15$\,mm, and LABCO's $33$\,mm gap against a $3$\,mm spread is the exception, a repeatable departure that still reaches the region.

Reaching the region, however, does not mean staying there. We rescore the same \textsc{MoveToRegion} trials using terminal containment and dwell, measuring whether the policy ends inside the region and the fraction of the episode spent there. Although all \textsc{Demo}-trained policies reach the region, LAPO\textsuperscript{*} never ends inside and spends only $7\%$ of the episode inside, whereas LABCO ends inside in $24$ trials and spends $74\%$ inside (Fig.~\ref{fig:real_world_setup}). Identical reaching scores therefore hide whether policies stay in the region. These outcomes also differ between training seeds, as PPO\textsuperscript{*}'s three \textsc{Demo} checkpoints end inside in $4/10$, $10/10$, and $0/10$ trials, and GAIFO's in $0/10$, $10/10$, and $0/10$. Further simulation training under mild initial-state shifts raises terminal containment for PPO\textsuperscript{*}, LABCO, and GAIFO, but lowers it for SMODICE from $30/30$ to $13/30$.

Object interaction transfers much less reliably. On \textsc{FixColour}, \textsc{Demo}-trained policies achieve only $2$ to $15$ successes out of thirty trials per method, despite the calibrated simulation and matched task-level observation and control interfaces. Simulated and physical scores remain positively associated across the thirty \textsc{FixColour} checkpoints of both training conditions ($\rho=0.53$), but the thirteen \textsc{Demo} checkpoints with a simulation score of $1.00$ achieve physical scores from $0.00$ to $0.70$, so a perfect simulation score does not guarantee physical success. With thirty trials per cell, the physical estimates separate the strongest from the weakest methods but not the full ranking. PPO\textsuperscript{*} succeeds in a fraction $0.50$ of its \textsc{Demo} trials (Wilson 95\% interval $0.33$--$0.67$) and GAIFO and SMODICE each in $0.07$ ($0.02$--$0.21$), while the intervals of PPO\textsuperscript{*}, LAPO\textsuperscript{*}, and LABCO overlap. LAPO\textsuperscript{*}'s \textsc{Demo} checkpoints succeed in $6$, $5$, and $0$ of ten trials, so the pooled counts do not capture variation across training runs.

The task score also leaves behavioural differences unresolved. Over thirty \textsc{Demo} trials, PPO\textsuperscript{*} moves the pusher $932$\,mm per episode and spends $27\%$ of its steps within $33$\,mm of the arena wall, whereas LABCO moves $539$\,mm and spends $1\%$ there. Scoring the same trials by their terminal instead of their best state lowers the \textsc{Demo} successes from $15$, $11$, $11$, $2$, and $2$ to $9$, $6$, $7$, $2$, and $1$ for PPO\textsuperscript{*}, LAPO\textsuperscript{*}, LABCO, GAIFO, and SMODICE, so some solved scenes are undone, but the strongest and weakest methods are unchanged. The \textsc{TestJitter} continuation changes \textsc{FixColour} success in both directions, with PPO\textsuperscript{*} falling from $15$ to $4$.

Fig.~\ref{fig:sim_real_trajectories} shows where physical execution departs from simulation. PPO\textsuperscript{*} and LAPO\textsuperscript{*}, which observe task reward, stay within $9$ and $2$\,mm of their simulated paths, whereas the reward-free methods depart substantially ($215$\,mm gap against a $55$\,mm spread for SMODICE, $140$\,mm against $180$\,mm for GAIFO).

\begin{table}[t]
\centering
\caption{\textbf{\textsc{FixColour} reset offsets, policy sensitivity, and reset replay.}
Yaw offsets are mean absolute differences between physical and nominal simulated orientations for the green pentagon (GP), green square (GS), and blue pentagon (BP), over the ten physical resets of each method's seed-0 \textsc{Demo} checkpoint; the last row averages all $300$ \textsc{FixColour} trials. Action change is the relative L2 change of the first deterministic action when the measured yaw replaces the simulated one in the nominal observation, before (raw) and after (clipped) applying the action bounds $[-1,1]$. The last four columns count successes over the thirty \textsc{Demo} trials of each method: in simulation from the nominal reset (Nom.), from the recorded physical reset (Rec.), and with only the recorded yaw (Yaw), and on hardware (Phys.).}
\label{tab:reset_sensitivity}
{\scriptsize
\renewcommand{\arraystretch}{1.08}
\setlength{\tabcolsep}{2.4pt}
\begin{tabular}{@{}lccccccccc@{}}
\toprule
& \multicolumn{3}{c}{\textbf{Yaw offset} [$^\circ$]} & \multicolumn{2}{c}{\textbf{Action ch.} [\%]} & \multicolumn{4}{c}{\textbf{Successes} [/30]} \\
\cmidrule(lr){2-4}\cmidrule(lr){5-6}\cmidrule(lr){7-10}
\textbf{Method} & GP & GS & BP & raw & clip. & Nom. & Rec. & Yaw & Phys. \\
\midrule
PPO\textsuperscript{*} & $8$ & $174$ & $34$ & $3$ & $0$ & $30$ & $15$ & $19$ & $15$ \\
LAPO\textsuperscript{*} & $8$ & $22$ & $46$ & $0$ & $0$ & $20$ & $20$ & $20$ & $11$ \\
LABCO & $9$ & $23$ & $9$ & $0$ & $0$ & $30$ & $25$ & $27$ & $11$ \\
GAIFO & $8$ & $133$ & $43$ & $34$ & $22$ & $30$ & $9$ & $9$ & $2$ \\
SMODICE & $11$ & $23$ & $160$ & $40$ & $37$ & $20$ & $0$ & $1$ & $2$ \\
\midrule
All trials & $45$ & $51$ & $52$ & & & & & & \\
\bottomrule
\end{tabular}
}
\vspace{-10pt}
\end{table}

The physical reset restores object positions but not their yaw (Table~\ref{tab:reset_sensitivity}). Across all $300$ \textsc{FixColour} trials, objects remain $4.5$--$7.3$\,mm from nominal on average, comparable to \textsc{TestJitter} at $\lambda=0.1$ (standard deviations $4.6$\,mm and $4.6^\circ$), whereas their absolute yaw offsets average $45^\circ$--$52^\circ$ and reach $180^\circ$. Offsets vary across resets: the green pentagon averages $8^\circ$--$11^\circ$, while the other two range from $9^\circ$ to $174^\circ$. A large yaw offset need not change the footprint, as for the green square. Policies differ in sensitivity to them. Measured positions barely change the first action (raw L2 norm at most $0.02$), whereas measured yaw changes it by $34\%$ for GAIFO and $40\%$ for SMODICE, against at most $3\%$ otherwise.

The uncontrolled reset explains part of the physical failures, but not all of them. To test this, we start the simulation from the reset recorded in each physical trial and roll out the same deterministic policy. Over the $150$ \textsc{Demo} trials, simulated success falls from $130$ at the nominal reset to $69$ at the recorded resets, and the checkpoint-level correlation with physical success, over all thirty checkpoints of both conditions, rises from $0.53$ to $0.79$. Replacing only the object yaw reproduces most of this drop ($76$ successes), whereas replacing only the positions leaves $104$, and the drop concentrates on GAIFO and SMODICE, the two methods whose first actions are most sensitive to yaw (Table~\ref{tab:reset_sensitivity}). The reset does not explain the remaining gap, however. Across both training conditions, $87$ of the $300$ trials succeed in simulation from their recorded reset but fail physically, and LAPO\textsuperscript{*} keeps all $20$ of its nominal \textsc{Demo} successes when replayed from the recorded resets, against $11$ physical successes. Resets sampled from a distribution fitted to the measured offsets give a similar mean simulated success ($0.53$, against $0.49$ for the recorded resets and $0.24$ physically) but a lower checkpoint-level correlation with physical success ($0.65$ against $0.79$), consistent with independent draws missing the yaw offsets that persist across consecutive physical resets.

We then drive the simulation from each recorded reset with the actions that the policy computed on the recorded physical observations, so that the simulation executes the physical action sequence without feedback from its own state. The simulated pusher follows the physical one closely, with a median deviation of $1.1$\,mm per step, but the objects diverge by more than $10$\,mm in $65\%$ of the trials, almost always before the pusher does and typically one step after the first physical contact. The same actions move the objects differently in simulation and on the real robot. Resetting the simulation to each recorded physical state and stepping it once gives the same picture: on steps where a physical object moved, the predicted object position deviates by a median of $17$\,mm from the recorded one, comparable to the $22$\,mm the object actually moved, against $0.3$\,mm on steps without contact, although restarting the pusher from rest also contributes. For LAPO\textsuperscript{*}, the executed action sequences succeed in simulation in $46$ of $60$ trials but physically in only $24$, consistent with a difference in how the objects respond to contact, since the commanded motion is the same. Both replays retain the simulated contact model and do not test perception, so they show which mismatches can change the outcome without apportioning the physical gap between them.

\textsc{MoveToCorner}, which requires pushing a block into a corner, remains at the floor on hardware. Three of the $120$ trials of PPO\textsuperscript{*} and GAIFO obtain a non-zero score, at most $0.06$. The largest reduction in the block's distance to the corner averages $31$ and $36$\,mm for PPO\textsuperscript{*} checkpoints and $20$ and $2$\,mm for GAIFO, so contact occurs, but the displacement remains far below what the task requires.

\section{Discussion}
\label{sec:discussion}

Cross-embodiment imitation requires transferring the demonstrated task while learning how the target robot can realise it. How well a method performs depends on the task-embodiment combination, so a result in one setting is an incomplete guide to another, and the shared-policy results show a similar dependence on the method and on what is shared: LAPO\textsuperscript{*} retains more performance across bodies, whereas GAIFO retains slightly more across tasks. The single-factor Panda experiments show that the action interface contributes to these differences, for both PPO\textsuperscript{*} and GAIFO, whereas replacing GAIFO's attention policy encoder with a feed-forward one did not improve its learning. This motivates learning task objectives that describe relevant environment effects while allowing different embodiments to use different motions. Representations could capture relations between objects and goals~\cite{Zambaldi2019Relational,Kapl2026ObjectCentric} while retaining attributes such as colour or shape when defining the task. These objectives must also be grounded in target interaction, in which a learner needs experience with object motion and contact to infer how to reproduce the demonstrated effects. Since undirected exploration rarely moves objects that the demonstrations move (Table~\ref{tab:coverage}), future methods could couple task-relevant representations with directed exploration towards feasible interactions expressed in the demonstrations.

Acquiring useful behaviour is an essential part of the learning problem, but methods also need to identify when it has been learned and keep it through the final checkpoint. The observed peak-final losses make checkpoint selection consequential for reward-free imitation, where the benchmark task score cannot serve as a selection signal. This motivates the development of criteria derived from demonstrations and learner interaction to identify competent behaviour throughout training~\cite{Hussenot2021HP}; the task score on every pair provides a reference against which such criteria can be compared. Initial-state shift introduces a related challenge, as the nominal scores become less informative as evaluation moves away from the demonstrated configurations. Future learning procedures should therefore be assessed for both retention during training and performance across initial-state distributions. Because \textsc{TestJitter} is parameterised by a continuous scale, curricula can begin with the demonstrated initial states and widen towards the shifts used for evaluation, with nominal performance retained as a reference.

Physical deployment makes efficient learning from target experience a practical priority. The $600$ evaluation trials require approximately $7.9$\,h of robot operation, including autonomous resets, so methods that require large physical episode budgets would incur substantial additional time. Matching the observation and control interfaces and calibrating the simulated motion are insufficient to ensure successful zero-shot transfer on \textsc{FixColour}. Replaying the measured resets and actions in simulation shows that both the uncontrolled object orientation and the response of objects to contact can change the outcome, which points to reset distributions and contact models calibrated on the arena as the next steps for the simulation. Future methods should therefore seek to reuse simulation-trained policies while correcting deployment mismatches using limited physical experience, or by learning directly on the real robot. Measured reset variation can inform simulation training, while autonomous reset allows direct fine-tuning and online learning~\cite{Sharma2022EARL} to be compared under controlled physical interaction budgets, within the limits on workspace, tool pose, height, speed, and acceleration imposed by the planar controller. These comparisons should measure improvement in both task success and task-relevant behaviour, with terminal containment and dwell distinguishing sustained occupancy from brief reaching, even at equal success scores.

Beyond the reported comparisons, the two platforms provide starting points for method development. Each task-embodiment pair is a self-contained problem with a defined interaction budget, and the demonstrations and scoring rule are shared across the embodiments of a task. The reference rows in Fig.~\ref{fig:miracle_results} identify pairs on which reward-based learning achieves high performance within that budget, so a method can be developed on such a pair and extended to a new task for the same body or a new body for the same task, with performance assessed separately on each pair; the role of interaction coverage, for example, can be tested by varying the interaction from which action-labelling methods learn. The environment exposes task and embodiment embeddings, the scene description, and proprioception, each method using a subset, and can sample tasks, embodiments, or both. Because a shared policy is still scored on every pair, the same pairs locate where shared training performs worse, as \textsc{MoveToCorner} does under every shared regime. On hardware, the shared object-centric observation interface gives simulation-trained policies the same state representation, and the arena can be configured for all eight task families inherited from MAGICAL using interchangeable target-region layouts and 3D-printed, ArUco-marked objects, supporting studies of simulation-to-real transfer, cross-task transfer, and curriculum learning on the same platform. On-robot policy adaptation, transfer across tasks, and curriculum learning are not evaluated in the present study.

\section{Limitations and Scope}
\label{sec:limitations}

MIRACLE studies a controlled subset of cross-embodiment IfO environments to keep comparisons interpretable. The implementation supports eight task families and four embodiment families, while the main analysis covers three core tasks and three target embodiments, with \textsc{MakeLine} retained as a separate long-horizon stress condition. Policies are trained for individual task-embodiment pairs so that outcomes remain tied to specific settings, and shared policies are scored per pair. In the shared regimes, most pairs receive less interaction, and networks are deeper, than in separate training; the control that matches both covers only PPO\textsuperscript{*} on four pairs.

The shared object-centric state interface maintains consistent observation semantics across embodiments, enabling the study of task and control differences without jointly learning visual correspondence from raw images. The choice of representation can nevertheless affect what the learner can infer. Hardware states are reconstructed through ArUco-based perception. Likewise, \textsc{TestJitter} varies initial states under controlled conditions; it does not establish robustness to arbitrary changes in perception, appearance, or the environment.

Evaluating the full task-embodiment-initial-state grid is computationally expensive. We therefore use a broader algorithm roster for the same-embodiment and severe-transfer evaluations in D4RL and carry representative IfO families, together with reward-available references, across the full grid rather than exhaustively evaluating every available method. Rankings concern the selected implementations under the reported budgets and configurations.

Physical experiments remain limited to a single Franka platform and arena, using policies trained in a separate point-mass simulation with planar control. \textsc{MoveToRegion} and \textsc{FixColour} form the main analysis, with \textsc{MoveToCorner} evaluated separately as a physical stress condition. To keep repeated evaluation tractable across methods, seeds, and conditions, we deploy fixed simulation-trained policies zero-shot. This measures the remaining transfer gap and motivates target-side adaptation, which is not evaluated here. The \textsc{TestJitter} continuation changes both training duration and reset distribution, so its effect is not attributable to jitter alone. Each physical evaluation cell contains thirty episodes from three independently trained checkpoints; pooled intervals reflect episode-level uncertainty, not variation across training runs.

\section{Conclusion}
\label{sec:conclusion}

MIRACLE evaluates imitation from observation across tasks with different interaction requirements, target embodiments with different control interfaces, and graded initial-state shifts, with task-specific actionless demonstrations and scoring rules shared across embodiments. How well an evaluated method performs depends on the task and body, and a result on one task-embodiment pair offers limited guidance for another. The single-factor controls and the interaction-coverage measurements suggest that inferring the demonstrated task is only part of the problem, since the target body must also realise it. Nominal scores also become less informative as initial states deviate from the demonstrations, and policies shared across tasks, bodies, or both score lower under the configured interaction budgets.

MIRACLE-Real extends this evaluation to a Franka robot arm with a calibrated point-mass simulation, a shared task-level observation interface, and autonomous reset. Simulated performance transfers to contact-free reaching but becomes less reliable for object interaction, and replaying the measured resets and actions identifies object orientation and contact as mismatches that can change the outcome. Task scores alone also do not fully describe deployed behaviour. Together, the two platforms provide a common setting for developing \ifo methods whose performance persists across tasks, bodies, initial states, and hardware, and for testing whether grounding the demonstrated task in the target's own interaction and controls makes such persistence possible.

\section*{Code and Video}
The benchmark code (\url{https://github.com/Alonso94/MIRACLE}) contains the MIRACLE tasks, embodiments, demonstrations, scoring rules, and reset distributions, together with the MIRACLE-Real perception, control, calibration, and autonomous-reset software and the arena's fabrication files and marker definitions. The learning code (\url{https://github.com/Alonso94/Alfa-d}) contains the evaluated methods with their hyperparameters and the scripts that run each reported experiment and generate its figures and tables. A video of simulated and physical episodes is available at \url{https://youtu.be/QmpJoKhQCB4}.

\section*{Acknowledgment}
This work was supported by the German Research Foundation (DFG) Emmy Noether Programme (CH 2676/1-1), the European Union's Horizon Europe project MANiBOT (Grant No.~101120823), and the European Research Council (ERC) project SIREN (Grant No.~101163933). Funded by the European Union. Views and opinions expressed are however those of the author(s) only and do not necessarily reflect those of the European Union or the European Research Council Executive Agency. Neither the European Union nor the granting authority can be held responsible for them. The authors gratefully acknowledge the scientific support and HPC resources provided by the Erlangen National High Performance Computing Center (NHR@FAU) of the Friedrich-Alexander-Universit\"at Erlangen-N\"urnberg (FAU); NHR funding is provided by federal and Bavarian state authorities. The authors also gratefully acknowledge the computing time provided to them on the high-performance computer Lichtenberg II at TU Darmstadt, funded by the German Federal Ministry of Education and Research (BMBF) and the State of Hesse. 

The authors used OpenAI's ChatGPT and Anthropic's Claude to assist with code implementation and manuscript writing refinement. The authors reviewed and edited the AI-assisted code and text and take responsibility for the final manuscript and associated implementation.

\bibliographystyle{IEEEtran}
\bibliography{main}

\end{document}